\documentclass[pdflatex,sn-basic,Numbered]{sn-jnl}

\usepackage{graphicx}%
\usepackage{multirow}%
\usepackage{amsmath,amssymb,amsfonts}%
\usepackage{amsthm}%
\usepackage{mathrsfs}%
\usepackage[title]{appendix}%
\usepackage{xcolor}%
\usepackage{textcomp}%
\usepackage{manyfoot}%
\usepackage{booktabs}%
\usepackage{algorithm}%
\usepackage{algorithmicx}%
\usepackage{algpseudocode}%
\usepackage{listings}%
\usepackage{capt-of}%
\usepackage{url}%

\theoremstyle{thmstyleone}%
\theoremstyle{thmstyletwo}%
\theoremstyle{thmstylethree}%
\begin{document}

\title[Curriculum scheduled reinforcement learning for ligand design]{Curriculum scheduled multi objective reinforcement learning with physical
plausibility terms for structure based ligand design}

\author*[1]{\fnm{M. Ahmed} \sur{Afzal}}\email{ahmed.afzal@comsats.edu.pk}

\author[1]{\pfx{Dr} \fnm{Tehseen} \sur{Zia}}

\affil*[1]{\orgdiv{Department of Computer Science}, \orgname{COMSATS
University Islamabad}, \orgaddress{\city{Islamabad}, \country{Pakistan}}}

\abstract{Generative models for structure based drug design often propose
molecules that score well on predicted affinity but carry strained torsions and
high internal energy, and such geometry rarely survives experiment. The field
answers this after the fact: benchmarks like PoseBusters and PoseCheck score
poses so pipelines can filter out failures. Filtering improves what is kept,
not what is produced, and the generator learns nothing from it.

We asked whether those constraints can be learned instead, and trained a pocket
conditioned autoregressive policy over ligand SMILES whose reward joins
torsional strain and internal energy to docking, an activity prior, drug
likeness and synthetic accessibility. Because timing is itself a design choice, we compared four ways of phasing them in on three CrossDocked2020
pockets.

In the shared warmup one molecule in 480 cleared a joint bar on
validity, docking, drug likeness, synthetic accessibility, strain and internal
energy, and none on one pocket. After training the adaptive
schedule cleared it about one in five on every pocket, the others one in 6 to
11. Strain and internal energy fell, docking improved even as molecules got
smaller, and PoseBusters validity rose from 75.6 to 83.7 percent on a check the
reward never saw, while PoseCheck clash counts rose. Two schedules matched on
total weight differed only in timing, the staged one better on three properties on every pocket over the final 30 steps. Training also shifted rings away from the five and six
membered range, and each cell used one seed. Here the reward did the filter's work.

\textbf{Scientific contribution} Physical plausibility terms usually applied as post
generation filters can instead be optimised during generation, raising the
yield of molecules meeting a joint physics, drug likeness and affinity bar from
one in 480 to one in five while docking score improves rather than
degrades. No arm removes the physical terms alone, so the gain belongs to the
whole reward. Two of the four are matched on total weight by construction, showing the gain depends on when objectives enter, not only
which. We release the pre registered protocol and the training and analysis
code.}


\maketitle

\section{Introduction}\label{sec:intro}

Structure based de novo design asks a generative model to propose ligands for a
given protein pocket. Autoregressive and diffusion models trained on
CrossDocked2020 \cite{francoeur2020crossdocked, luo2021sbdd} now produce
chemically valid molecules whose docking scores approach those of reference
ligands \cite{guan2023targetdiff, qu2024molcraft}, and reinforcement learning is
routinely used to steer such models toward several objectives at once
\cite{loeffler2024reinvent4, bou2024acegen}.

The molecules that result often do not survive contact with reality. Clinical
attrition has many causes and most of them are not geometric
\cite{harrison2016attrition}, but a more specific problem sits between a
generative model and any experiment: the molecule may not be able to adopt the
conformation its score assumed. Karczewski et al.\ identify the mechanism.
Because a docking program redocks the ligand before scoring it, the precise 3D
conformation the model proposed has little effect on the Vina score, so an
affinity reward cannot teach a model to produce sound geometry
\cite{karczewski2025expressivity}. The evidence that this matters is already in
the literature. TAGMol steers diffusion sampling with the gradient of an
affinity predictor. Its own PoseCheck evaluation found fewer clashes than
TargetDiff, 6.05 against 9.19, but higher strain energy, 2143 against 1258,
which the authors attribute to the coordinate guidance itself
\cite{dorna2024tagmol}. Optimising harder for predicted affinity made the
geometry worse.

The field's response to physical implausibility has been to measure it and then
discard what fails. A row of benchmarks now measures how sound generated
geometry is, and they agree that most of it is not;
Section~\ref{sec:related} goes through them. One figure fixes the scale.
MolGenBench evaluates seventeen methods and reports a best de novo hit rate of
0.124 percent on CrossDocked proteins \cite{cao2026molgenbench}. Measurement
is a diagnosis, not a treatment, and it is expensive, because the generator is
never told what it got wrong. The remedy those studies propose is a better
filter. PoseBusters established the diagnosis by running a battery of physical
and geometric checks over generated poses and keeping the ones that pass
\cite{buttenschoen2024posebusters}, and MolGenBench concludes from its survey
that the field needs more rigorous post generation filtering
\cite{cao2026molgenbench}. Our question is the same one read from the other
side. Rather than measure these quantities after generation and discard what
fails them, we put them in the reward and measure them on what the trained
policy produces, including with the two external tools the reward never saw. In our own system the pretrained prior required
480 generated molecules to obtain one that cleared a joint bar on validity,
docking, drug likeness, synthetic accessibility, torsional strain and internal
energy, and on the third pocket it produced none in 480 samples.

We tested whether those constraints can be learned instead. We placed torsional
strain and UFF internal energy in the reward alongside docking, a learned
activity prior, QED and synthetic accessibility, and trained a pocket
conditioned autoregressive policy over ligand SMILES. The objectives trade off against one another, so how they are introduced may matter as much as which are present. We compared four
schedules: flat weights throughout, three staged weight vectors, objectives
switched on in groups, and an adaptive schedule that adds the next objective
when a pre registered improvement milestone is met. A single arm can show that an effect exists, but only a graded set of arms
can show what produces it. Two of the four spend an identical total weight
budget on every objective by construction, so timing can be separated from
weight. Everything else was held fixed: the same policy, the same six
objectives, the same prior calibrated normalisation, the same oracle budget,
the same seed and a shared validity warmup. Every generated molecule, valid or
not, was logged with all of its property values.

Yield rose from one passing molecule in 480 to one in 4.8 to 5.2 under the adaptive schedule and one in 6.3 to 10.7 under the other three, reaching one in 4.8 even on the pocket where the prior found none in 480. Validity rose from 0.19 to 0.40 up to 0.92 to 0.94, torsional strain fell by 50 to 70 percent, internal energy by 42 to 68 percent, and docking score improved by 0.13 to 1.04~kcal/mol at the same time. Size accounts for much of the internal energy drop on two pockets (Section~\ref{sec:size}). The schedule
itself contributes: on the weight matched pair the staged schedule was better on synthetic accessibility, steric clash and drug likeness on all three pockets, measured over the last 30 steps on every valid molecule. Table~\ref{tab:main} covers a longer window and only the docked molecules, where the drug likeness advantage on P0 is too small to survive. Three boundaries apply to all of this. Each cell
used a single random seed, so the comparison between schedules rests on the sign
being the same across three independent pockets, while the prior to trained comparison is a molecule level measurement, which gives precision within a run rather than variance between runs, and rests on one warmup. Absolute affinities stay below
published structure based models. And training shifts the ring size
distribution away from the five and six membered range rather than toward it,
which shrinks the share of conventional molecules while leaving the gains
within that share intact.

Three contributions follow. Physical plausibility terms are optimised during
generation rather than filtered for afterwards, and tested with two tools the
reward never saw (Sections~\ref{sec:gain} and~\ref{sec:hacking}). The timing
of an objective is separated from the weight it carries by a pair of arms
matched on total weight, which a single arm cannot do
(Section~\ref{sec:timing}). And one pipeline scores the prior and the trained
policies alike, with every schedule comparison checked against molecular size
first (Sections~\ref{sec:cost} and~\ref{sec:size}).

\section{Related work}\label{sec:related}

\subsection{Physical plausibility in generative design, and how it is enforced}

The standard tools in this area measure quality and leave the response to the
user. PoseBusters runs eighteen chemical and geometric checks on a pose
\cite{buttenschoen2024posebusters}. PoseCheck measures steric clash and strain
energy, and reports a median strain of 102.5~kcal/mol for the CrossDocked
reference set against 1241.7 for TargetDiff \cite{harris2023posecheck}. GenBench3D reports that 3D validity on raw
generated molecules ranges from 0.4 to 11 percent across six models and
concludes that nearly nine out of ten generated molecules have an unlikely
geometry \cite{baillif2024genbench3d}. Beyond Affinity ranks fifteen models by
median strain energy and names an affinity validity trade off, although it
makes no recommendation about objectives \cite{zheng2026beyondaffinity}.
MolCRAFT turns the measurement into a metric: Binding Feasibility is the share
of molecules simultaneously below a Vina threshold, below a strain threshold
and within 2~\AA{} RMSD, which is a filter pass rate \cite{qu2024molcraft}.
MolGenBench evaluates seventeen methods and concludes that its findings
underscore the need for rigorous post generation filtering
\cite{cao2026molgenbench}. We take the opposite view, and the rest of this
paper is the measurement that supports it. DrugRPG is the nearest published
statement of the same concern, contrasting itself with models that rely on post
hoc filtering and noting that physical flaws are often masked by redocking
\cite{liu2026drugrpg}.

Some work does put physics inside generation, and the principle is not ours to
claim. Simm et al.\ reward the negative change in PM6 energy as an agent places
atoms from a bag onto a 3D canvas, with no protein and no drug likeness
objective \cite{simm2020molgym}. RLPF fine tunes an unconditional equivariant
diffusion model with the root mean square of atomic forces as the reward
\cite{zhou2025rlpf}. ADT uses xTB relaxation strain as a graded reward for a
scaffold conditioned transformer, with steric clash applied as a filter before
relaxation rather than as a reward term; it is a single author preprint without
peer review \cite{kotani2026adt}. DrugRPG applies a clash penalty as a gradient
step during reverse diffusion sampling, not in the training objective
\cite{liu2026drugrpg}. PILOT guides pocket conditioned diffusion with
surrogates for synthetic accessibility, docking and potency, and evaluates
strain and clash afterwards with PoseCheck rather than optimising them
\cite{cremer2024pilot}. PockLigGPT argues that docking gains may not carry over
to ligand efficiency, and then computes no ligand efficiency metric
\cite{varaspardo2026pockliggpt}. In the work we surveyed, none of these is pocket
conditioned alongside both docking and a learned activity prior, none
combines torsional strain with internal energy, and none schedules any of these
terms over training. Two papers state the gap in their own words. DePPA is a
pocket conditioned diffusion model fine tuned with reinforcement learning on a
fixed weighted reward, and it reports that its conformational metrics are not
explicitly optimised as reward signals \cite{xue2026deppa}. The reinforcement
learning reward of the backbone we build on contains no physical term either
\cite{hu20253dmolformer}.

\subsection{Multi objective rewards and scheduling in molecular reinforcement
learning}

A reward over several objectives has to be aggregated into one number, and the
usual choices are a weighted sum, a product or a Chebyshev form
\cite{fromer2023mooreview}; Zhu et al.\ compare the weighted sum against
Tchebycheff inside a GFlowNet acquisition optimiser and find the weighted sum
better \cite{zhu2023gflownet}. Guo et al.\ built curriculum learning into
REINVENT, training the agent on ordered intermediate objectives before switching to a production objective that
combined a docking constraint with QED, and report faster learning and better
molecules on PDK1 \cite{guo2022curriculum}. REINVENT 4 generalises this as
staged learning, which its authors describe as curriculum learning by another
name \cite{loeffler2024reinvent4}. Leuschner and Palomino-Hernandez crossed
three scalarisations with six weight schedules on logP and synthetic
accessibility targets, and found that on a target the prior already supported,
every scheduling scheme reached the same reward as static weights
\cite{leuschner2026scalarization}. HybridMolGen runs a three phase curriculum
on ligand based benchmarks without docking \cite{amiri2026hybridmolgen}, and
Hou combines preference optimisation with a curriculum that is not separately
ablated \cite{hou2025dpo}. DrugEx v2 found that moving from a Pareto reward to
a weighted sum raised desirability while lowering diversity and QED, an
aggregation change that left the primary objective roughly where it was and
moved the secondary properties \cite{liu2021drugex}. Thomas et al.\ ran the
most systematic controlled study of reinforcement learning components for
chemical language models, and state that they did not test reward schedules
\cite{thomas2025reinforcing}. Svensson et al.\ report that extrinsic rewards
converge to similar values across diversity aware methods, so those methods
differ in diversity rather than in the primary objective
\cite{svensson2024diversity}.
Across this literature the scheduled objectives are affinity, drug likeness and
synthesisability. Conformational strain and internal energy are not among them,
and in the work we surveyed no study separates the effect of timing from the
effect of total weight.

Learned activity predictors beside a docking score have a close precedent in
this journal. Kumar et al.\ combine an in house potency regression model with a
docking score, QED and alert filters under a weighted geometric mean. They note
that under a weighted arithmetic mean a low score on one component can be
offset by higher scores on others \cite{kumar2026ret}. That observation is why
our own reward uses an explicit divisor rather than an unbounded sum.

One decision below the reward belongs here, because it is where the scheduling
question meets the optimiser. A scalarised reward that gains a term partway
through training changes scale at that moment, and an advantage taken against a
running baseline carries the old scale until the baseline catches up. Thomas et
al.\ name the baseline and the advantage estimator as components that matter for
chemical language models \cite{thomas2025reinforcing}, and outside chemistry the
move from a learned critic to standardising returns within a group of samples
drawn for one prompt was made by group relative policy optimisation
\cite{shao2024grpo}. Ours sits between them, keeping a moving average baseline
on the whole reward and standardising only the quality component within each
batch. Section~\ref{sec:optim} gives the form and says plainly that it is
untested here.

\subsection{Evaluation, and the size dependence of docking scores}

Docking scores rise with molecular size. DOCKSTRING states that scores are
biased toward high molecular weight and lipophilicity, and mitigates this with
a drug likeness penalty rather than a size normalised score
\cite{garciaortegon2022dockstring}. Ciepli\'nski et al.\ measure the
correlation with molecular weight and rotatable bond count and propose no
correction \cite{cieplinski2023dockwell}. The clearest case sits inside one
method. The small, base and large variants of MolCRAFT move Vina Dock from
$-6.98$ to $-7.92$ to $-9.25$~kcal/mol while their mean molecule size rises
from 17.8 to 22.7 to 29.4, and the authors note that Vina Dock can be hacked by
generating larger molecules \cite{qu2024molcraft}. They report that quantity as
molecule size without defining it, and the variants are stratified rather than
one model resized, so we read it as a consistent direction and not as a
measured slope. Augmented Hill Climb is the one case we found of treating size as something to
control rather than to observe, making heavy atom count an objective in its own
right \cite{thomas2022ahc}. Saturn computes ligand efficiency as a
supplementary comparison \cite{guo2026saturn}, while PMO-Dock,
the newest benchmark for structure based optimisation, reports no size
normalised metric and no heavy atom column \cite{simonyan2026pmodock}. Because
a reward schedule can change the size distribution of what it generates, any
comparison between schedules has to control for size. We do that in
Section~\ref{sec:size} as a check on our own comparison.

\section{Methods}\label{sec:methods}

\subsection{Generative policy}

The policy $\pi_\theta$ is the dual channel architecture of 3DMolFormer
\cite{hu20253dmolformer}, used from a pretrained checkpoint: a token channel
and a parallel numerical channel, 12 layers, 12 attention heads, model
dimension 768, feedforward dimension 3072, context length 2048, pre norm with a
causal mask, and roughly 92 million parameters. The published architecture
matches our configuration term by term, including the coordinate scaling factor
of 5. The prompt carries the pocket residues and their heavy atom 3D
coordinates, the coordinates entering through the numerical channel, and ends
at the ligand start token. Prompt lengths are 1641, 1577 and 1765 tokens for
the three pockets used here, the vocabulary is 101 tokens, and the generation
budget is 200 tokens. Generation emits ligand SMILES tokens only and stops at
the ligand end token, so the policy produces no ligand coordinates; the pose
prediction fine tuning stage of the original work is not applied. The ligand is
generated one token at a time,
\begin{equation}
\pi_\theta(x \mid c) = \prod_{t=1}^{T} \pi_\theta(x_t \mid x_{<t}, c),
\label{eq:policy}
\end{equation}
where $x = x_{1:T}$ is a tokenised SMILES string, $c$ is the pocket prompt and
$T \leq 200$. The three pockets come from the CrossDocked2020 test split:
BSD\_ASPTE (receptor 2z3h, chain A), GLMU\_STRPN (4aaw, A) and GRK4\_HUMAN
(4yhj, A), called P0, P1 and P2 below.

Sampling is constrained. At each step a mask removes tokens that the SMILES
grammar or the valence of the partial molecule forbids, and the rest is
truncated to the ten highest scoring tokens before sampling at temperature 1.0.
The mask prefers no atom over another; it removes only continuations that cannot
complete into a molecule. Let $S_t$ be the support that survives both steps.
Each factor of Eq.~\eqref{eq:policy} is the model distribution renormalised over
$S_t$ rather than over the full 101 token vocabulary, and the $S_t$ recorded
during sampling is reused whenever a sequence is rescored, so the policy, the
behaviour policy, the prior, the entropy and the Kullback Leibler term are all
evaluated on one support. This bounds what the validity figures of
Section~\ref{sec:results} mean: they sit on top of a decoder that already
refuses impossible tokens, not on free running generation.

The reinforcement learning objective is the expected reward under the policy
with a Kullback Leibler anchor to the frozen pretrained prior $\pi_0$,
\begin{equation}
\max_\theta \; \mathbb{E}_{x \sim \pi_\theta(\cdot \mid c)}\big[R(x,c)\big]
\;-\; \beta \, \mathrm{KL}\!\left(\pi_\theta \,\|\, \pi_0\right)
\;+\; \eta \, \mathcal{H}[\pi_\theta],
\label{eq:objective}
\end{equation}
where $\beta = 1.0$ and the entropy coefficient $\eta = 0.005$ were both fixed
in the pre registration and never tuned. Anchoring a fine tuned molecular
policy to its pretrained prior, so that the reward cannot pull it off the
chemistry the prior learned, goes back to the augmented likelihood of Olivecrona
et al.\ \cite{olivecrona2017denovo}; we impose it as an explicit Kullback Leibler
penalty rather than inside the likelihood. The anchor stops the policy drifting
away from valid chemical syntax, and the entropy term slows the collapse onto a
single scaffold that a scalarised reward invites. This is the idealised
objective; Eq.~\eqref{eq:loss} is the estimator actually minimised, and
Section~\ref{sec:optim} says where the two differ.

\subsection{Objectives and oracles}

Six objectives enter the reward. Docking score $d$ is the best QuickVina 2
score \cite{alhossary2015quickvina2}, which uses the AutoDock Vina scoring
function \cite{trott2010vina}, in a 20 by 20 by 20~\AA{} box centred on the
reference ligand, at exhaustiveness 4, with one CPU core per job. The search
seed comes from the SMILES string, so the same molecule always gets the same
search. The activity prior is the output of a graph neural network with five GIN
layers and two GAT layers, about 5 million parameters, pretrained on ChEMBL
\cite{gaulton2017chembl} and fine tuned on the PDBbind refined set 2020
\cite{liu2017pdbbind}. We call it an activity prior rather than a bioactivity
predictor because it never receives the pocket: it scores a ligand on how much
it resembles active chemistry in general, and it cannot represent affinity for
a particular target. QED \cite{bickerton2012qed}, the synthetic accessibility
score SA \cite{ertl2009sa}, torsion strain and UFF internal energy all come
from RDKit \cite{rdkit}. Torsion strain is a dimensionless sum over all bonds
of a per bond heuristic; it is not a per rotatable bond mean and it is not in
kcal/mol. Internal energy is computed with UFF alone. We also compute and log a steric
clash score for every molecule. It sums, over the molecule's own non bonded
atom pairs, how far each pair falls inside 0.8 times the sum of its van der
Waals radii, so it measures clash within the ligand and not contact with the
pocket. It never enters the reward and it never filters a molecule, so six of
the seven measured properties are rewarded. The hard constraint gates are likewise computed and logged
without filtering the scoring path, so every valid molecule is docked
regardless of its property values.

The two affinity signals are deliberately different. Docking gives a pose level
estimate of geometric complementarity to this pocket. The surrogate gives a
ligand level estimate of binding affinity learned from PDBbind, which carries
measured affinity labels, and it is therefore sensitive to chemistry that the
docking function scores poorly. The surrogate is ligand only and never receives
the pocket. Section~\ref{sec:limits} takes up what its training set may overlap
with. Both terms are predictions of affinity, not evidence of biological
activity.

The physical terms are evaluated on a conformer generated from the molecular
graph with ETKDGv3, rather than on the pose produced by docking. Torsion strain
and the steric clash score are read off that conformer as embedded; the
conformer is then relaxed with UFF and the internal energy is the UFF energy of
the relaxed geometry. This is deliberate. A pose dependent strain measurement conflates two
separate properties: how well a molecule can adopt a low energy conformation at
all, and how well that conformation happens to fit one particular pocket. It
also makes the reward sensitive to the docking program's search behaviour. Measuring
strain on the molecule's own geometry isolates the intrinsic property
we intend to optimise: whether the graph the policy proposes can exist in a low
strain conformation. The same quantity, UFF internal energy relative to the
relaxed state, is what PoseCheck uses to assess generated poses
\cite{harris2023posecheck}, so the reward term is commensurable with the
field's standard evaluation. Validating strain reduction in the pocket bound
geometry requires a model that emits ligand coordinates and is left to future
work.

\subsection{Reward normalisation}

Six objectives on six different scales cannot be added together, so each is
first mapped onto a common zero to one range and only then combined into a
single dimensionless score. That is the desirability function approach of
multi parameter optimisation in drug discovery \cite{segall2012mpo}. Our
departure from it is where the endpoints come from: a desirability function is
usually shaped by hand from what a chemist considers acceptable, whereas we read
both endpoints off the frozen prior's own output, so that a reward of 0.5 means
the same thing on every objective and every pocket, namely the middle of what
this prior produces for this pocket. Each raw objective value $m_j$ is therefore
mapped to the unit interval using percentiles estimated from the frozen prior,
\begin{equation}
n_j(m) = \mathrm{clip}\!\left(\frac{q_j^{95} - m}{q_j^{95} - q_j^{5}},\, 0,\, 1\right)
\label{eq:norm}
\end{equation}
for objectives to be minimised, with the complementary form
$(m - q_j^{5})/(q_j^{95} - q_j^{5})$ for objectives to be maximised. Here
$q_j^{5}$ and $q_j^{95}$ are the fifth and ninety fifth percentiles of objective
$j$ among at least 300 docked molecules drawn from the frozen prior for that
pocket. We fixed the bounds before training and never updated them during a
run. Table~S1 gives the full calibration. An earlier calibration from 23 to 70 molecules gave unstable bounds: the activity prior's $q^{5}$ on P2 was $-17.23$ then and $-8.77$ at $n = 300$. We
therefore repeated it at the larger sample size before any production run.

\subsection{Reward composition}

The reward of molecule $i$ combines a validity term, a size term and a schedule
specific quality term,
\begin{equation}
R_i = \frac{V_i + \gamma Z_i + Q_i}{D},
\label{eq:reward}
\end{equation}
where $Z_i \in [0,1]$ is the size term of Eq.~\eqref{eq:size}, $Q_i$ is the quality term of
Eqs.~\eqref{eq:a1} to \eqref{eq:a34}, $\gamma = 1.5$, and $D$ normalises the reward to the unit
interval. $V_i \in \{0,1\}$ is the validity indicator and requires three things, not one:
the sequence must emit the end token within the 200 token budget, the string
must parse under RDKit, and the molecule must have at least four atoms. The
last condition stops a tiny fragment collecting the validity and size reward;
truncated sequences count as invalid because their closing ring bonds and
branches are missing, so parsing them would describe a molecule the policy never
finished. Invalid strings receive $R_i = 0$ and stay in the loss, so the policy
is penalised for them rather than shielded from them. The size term is piecewise in heavy atom count $h$,
\begin{equation}
Z(h) = \begin{cases}
(h-8)/10, & h < 18 \\
1, & 18 \le h \le 38 \\
(48-h)/10, & h > 38
\end{cases}
\label{eq:size}
\end{equation}
clipped to $[0,1]$ and set to zero outside $8 \le h \le 48$. Every molecule
between 18 and 38 heavy atoms receives the same size reward, so once a molecule
is inside that window the reward does nothing to stop it drifting toward the
top of the window. We return to that point in Section~\ref{sec:size}.

\subsection{The four schedules}\label{sec:gate}

All four schedules optimise the same six objectives and differ in the weight each objective carries at each step. The stage structure also fixes when the baseline and replay buffer are cleared (Section~\ref{sec:optim}), so A1, having no stage switch after the warmup, never clears them while the others do. Let $\mathcal{O}$ be the full
objective set, $w_j^{(s)}$ the weight of objective $j$ in stage $s$, and
$\mathcal{A}_t$ the set of objectives active at step $t$.

\emph{A1, flat.} Fixed weights throughout,
\begin{equation}
Q^{\text{A1}} = \kappa \sum_{j \in \mathcal{O}} \bar w_j \, n_j,
\qquad \bar w_j \approx \tfrac{1}{3}\textstyle\sum_{s=1}^{3} w_j^{(s)},
\label{eq:a1}
\end{equation}
with $\kappa = 9.0$. The configured $\bar w_j$ are the stage means rounded to
three decimal places, which is how they appear in the released code
and in Table~\ref{tab:weights}.

\emph{A2, staged weights.} Three stages of 150 post warmup steps each, with
weights that move from docking heavy to physics heavy,
\begin{equation}
Q^{\text{A2}}_{s} = \kappa \sum_{j \in \mathcal{O}} w_j^{(s)} \, n_j.
\label{eq:a2}
\end{equation}
Table~\ref{tab:weights} gives the three stage vectors and their mean. Both
vectors sum to exactly 1.000, so A1 and A2 spend an identical total weight, and
per objective they agree to three decimal places: docking and torsion strain
match exactly and the other four differ by 0.000333, or 0.36 percent of the smallest. We report the rounding rather than call the match exact. A difference
that size cannot produce the effects of Section~\ref{sec:results}, which run to
factors of two in yield, but the control is a rounded one and the reader should
know it.

\begin{table}[tbp]
\caption{The weight budget control. A1's fixed weight vector is the arithmetic mean of A2's three stage vectors, rounded to three decimal places. Both vectors sum to exactly 1.000, so the total weight is identical; per objective, docking and torsion strain match exactly and the other four differ by 0.000333. The two schedules therefore spend the same weight budget and differ in when they spend it, which is what allows timing to be separated from weight.}
\label{tab:weights}
\begin{tabular}{lrrrrr}
\toprule
Objective & A2 stage 1 & A2 stage 2 & A2 stage 3 & mean & A1 fixed \\
\midrule
Docking & 0.60 & 0.40 & 0.35 & 0.4500 & \textbf{0.450} \\
Activity prior & 0.06 & 0.14 & 0.09 & 0.0967 & \textbf{0.097} \\
QED & 0.07 & 0.13 & 0.08 & 0.0933 & \textbf{0.093} \\
SA & 0.07 & 0.13 & 0.08 & 0.0933 & \textbf{0.093} \\
Internal energy & 0.14 & 0.14 & 0.28 & 0.1867 & \textbf{0.187} \\
Torsion strain & 0.06 & 0.06 & 0.12 & 0.0800 & \textbf{0.080} \\
\bottomrule
\end{tabular}
\end{table}

\emph{A3, staged pairs, and A4, adaptive.} Objectives are switched on rather
than reweighted, and each active objective carries the same coefficient,
\begin{equation}
Q^{\text{A3,A4}}_{t} = \lambda \sum_{j \in \mathcal{A}_t} n_j,
\qquad D_t = 1 + \gamma + \lambda\,|\mathcal{A}_t|,
\label{eq:a34}
\end{equation}
with $\lambda = 1.5$. A3 activates objectives cumulatively: docking and
the activity prior in stage 1, adding QED and SA at step 225, and adding torsion
strain and internal energy at step 375, so the active set grows from two to
four to six.

The two coefficients are tied to each other, and that also fixes $D$. The
normalised objectives $n_j$ lie in $[0,1]$, and the weights sum to one in A1 and
in every stage of A2 (Table~\ref{tab:weights}), so $Q$ reaches at most $\kappa$
in those two arms and the constant of Eq.~\eqref{eq:reward} is $D = 1 + \gamma +
\kappa = 11.5$ for both. In A3 and A4, $Q_t$ reaches at most $\lambda
|\mathcal{A}_t|$, so $D_t$ grows with the active set, from 5.5 with two
objectives to 11.5 with six. We chose $\kappa = 6\lambda$ for that reason: once
all six objectives are active, all four schedules divide by the same number, so
the arms differ in when objectives enter and not in how the reward is scaled,
which is what the comparison is supposed to isolate. In the same spirit $\gamma
= 1.5$ gives the size term the coefficient of one active objective. Of the four constants only $\zeta$ (Eq.~\ref{eq:adv}) has no such argument behind it, and it is the one the
design cannot separate, as noted below. A4 switches objectives on one at a time, in the order docking,
the activity prior, QED, SA, torsion strain and internal energy. The order has a chemical
rationale: a molecule that does not bind makes the remaining objectives
irrelevant, drug likeness follows, and physical refinement comes last because
it shapes a scaffold that already satisfies the earlier criteria. Both are instances of curriculum learning, which trains on an easier task first
and introduces harder material once the earlier material has been learned
\cite{bengio2009curriculum}, with the difference that what is staged here is the
reward rather than the data. A3 fixes the stage boundaries in advance. A4 instead
adds the next objective once the current one has improved by a pre registered
margin,
\begin{equation}
\text{introduce } j{+}1 \text{ at } t \iff
\underbrace{t - t_j \ge 40}_{\text{minimum phase}} \wedge
\Big(\underbrace{\mathrm{MA}_{15}(f_j)_t - L_j \ge k\,\tilde\sigma_j}
_{\text{milestone}}
\;\vee\; \underbrace{t - t_j \ge 100}_{\text{forced}}\Big).
\label{eq:milestone}
\end{equation}
Both branches are part of the rule. Nothing is added inside a minimum phase of
40 steps; after it, an objective enters either because the current one cleared
its margin or because the 100 step ceiling expired. The forced branch keeps one
stalled objective from consuming the run, which would leave the arm training on
two objectives and no longer a schedule at all. It fired once across the three
adaptive runs, for the activity prior on P2.

The focus metric $f_j$ is the mean of objective $j$ over the valid molecules in
that step's batch of 32, and $\mathrm{MA}_{15}$ is the mean of the last fifteen
such values, taken in the direction that is good for the objective. For docking
it is not the raw score but the size residual $f = d - (\hat\alpha + \hat\beta
h)$ from the per pocket calibration fit, so a policy cannot clear the docking
milestone by growing its molecules; Section~\ref{sec:size} is why that
precaution was taken.

Neither the reference level nor the margin is the obvious choice, so we state
both exactly. $L_j$ is the mean of $f_j$ over the fifteen steps immediately
before objective $j$ entered at step $t_j$. Docking is the exception: it is
active from the first post warmup step, so no steps precede it and
$L_{\text{docking}}$ is the mean over the first fifteen post warmup steps
instead. Those steps already carry the docking reward, which makes the docking
milestone a slightly harder test than the other five, because part of the early
gain sits inside the reference level rather than above it.

The margin uses $\tilde\sigma_j = (q_j^{95} - q_j^{5})/3.29$, a robust scale
estimate read off the same percentiles as Eq.~\eqref{eq:norm}, with $k = 0.25$;
the divisor is the width of the central 90 percent of a normal distribution in
standard deviations. We used it rather than the sample standard deviation of
Table~S1 because the prior's property distributions are
heavily right skewed, above all internal energy, where a few strained
conformers pull the sample value far above the spread of the bulk and a margin
set from it would have demanded an implausible gain before anything could
enter. The two agree where the distribution is near symmetric and part where it
is not: within 9 percent for QED, SA and torsion strain on all three pockets, the widest being QED on P2, where $\tilde\sigma_j$ is 0.1953 against a sample s.d.\ of 0.2127, a gap of 8.2 percent; the rounded s.d.\ column of Table~S1 is too coarse to reproduce that figure, so the unrounded pair is given here. Internal energy on P0 is 23 percent apart, 117.48 against 153.15. Reproductions should use
$(q^{95} - q^{5})/3.29$, not the s.d.\ column.

The phase clock starts at step 0 for the first objective rather than at the end
of warmup, so docking's 40 step minimum is already satisfied when scoring
begins and its 100 step ceiling falls at step 100 of the run.

Table~S2 gives the arithmetic for every introduction the rule
made, so the reader can check the rule against the runs rather than take it on
trust. Fourteen of the fifteen introductions were triggered by the milestone and
one by the ceiling, the forced case being the activity prior on P2 at step 100, where
the size residual had improved by 0.216 against a margin of 0.389 and so fell
short. Where the milestone did fire, it usually fired with room to spare: the
improvement exceeded the margin by a factor of 1.01 to 3.01, and the median
factor is 1.58.

That leads to the honest reading of this arm, which is narrower than the name
suggests. In ten of the fourteen milestone cases the phase lasted exactly 40
steps, the minimum. The improvement was already in hand when the floor expired,
so the floor and not the test decided the timing, and A4 ran close to the
fastest pace its own parameters allow. The rule therefore did two things in
these runs: it set a pace, and on one pocket out of three it detected a stalled
objective and waited. It did not finely pace five introductions against five
measured curves.

The sequences of entry steps make this concrete, and on one pocket they leave
nothing for the gate to have done. On P1 the five objectives entered at steps
97, 137, 177, 217 and 257, which is the first entry plus 40 steps repeated: a
fixed timetable would have produced that run exactly. P0 is close, 92, 146, 186,
226 and 266 against 92, 132, 172, 212 and 252 for a timetable started at the
same step, the whole difference being the 54 step second phase. P2 is the one
that departs, in both directions. Its first introduction came from the forced
branch at step 100 with the milestone unmet, and its last came at step 307
rather than 260, waiting 87 steps because the test had not yet passed. So the
gate's two guards bound on different pockets: the floor where learning was
quick, the ceiling and the test where it was not.

The consequence for what we may claim is specific. The experiment that would
separate the gate from a timetable is an arm that introduces one objective every
40 steps with no test at all, and we did not run it. A4's advantage over A1, A2
and A3 is therefore an advantage of this realised schedule, which is largely a
40 step timetable, and not evidence that the gating produced it. We keep the
name because it describes the mechanism, which has three branches and used two
of them, but the mechanism's value over a fixed pace is untested here.

\begin{figure}[tbp]
\centering
\includegraphics[width=\textwidth]{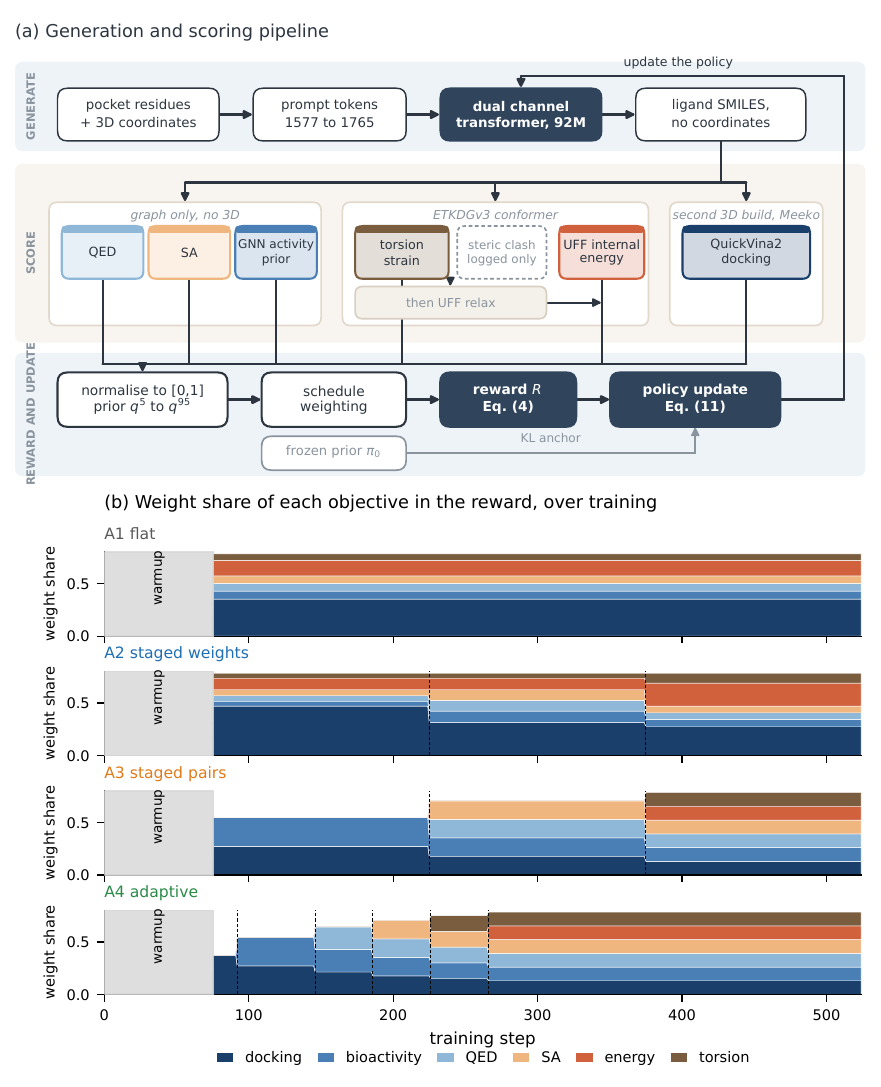}
\caption{The system and the experimental manipulation. (a) The pocket enters as
residues and their heavy atom 3D coordinates and the policy emits ligand SMILES
only, so no geometry comes from the model. The string is then scored along the three
routes marked on the panel: from the graph alone, from one ETKDGv3 conformer,
and from a second 3D structure that docking builds for itself with Meeko.
Torsion strain and the steric clash score are read off that conformer as
embedded, the internal energy off it after a UFF relaxation. Six of the seven
scorers
enter the reward; steric clash, drawn with a dashed border, measures overlap
within the ligand rather than contact with the pocket and is logged but never
rewarded and never used to filter. (b) Weight share of each objective over training, for the four
schedules. The grey band is the shared 75 step validity warmup. Dashed vertical
lines mark stage switches for A2 and A3 and the measured introduction steps for
A4 on pocket P0, which were 92, 146, 186, 226 and 266.}
\label{fig:design}
\end{figure}

Figure~\ref{fig:design}b shows the weight share of each objective over training
for all four schedules.

A1 and A2 are weight matched to each other. A3 and A4 use the coefficient
scheme of Eq.~\eqref{eq:a34}, where the divisor grows with the number of active
objectives. Docking therefore takes 35 percent of the highest reward a molecule
can earn in A1, and 27 percent in the first stage of A3. The A1 to A2 pair and the
A3 to A4 pair are therefore not weight matched against each other, and we say
below where that matters.

\subsection{What each schedule is for}

Each of the four answers a different question. A1 is the control; without it there is no statement that scheduling does
anything. A2 makes the comparison non trivial, because A1 uses the rounded time average of A2's three stage vectors. Without A2 a reader could reasonably say
that any gain came from giving the physical terms more total weight, and with
A2 that explanation is excluded by construction. A3 tests gradual reweighting
against hard activation. A4 tests whether the schedule can be learned rather
than fixed in advance, which is what a practitioner needs, since a hand
designed schedule has to be retuned for every new target. Together the four
produce something no pair could, which Section~\ref{sec:ranking} draws on.

We do not claim to isolate every component. The study asks one question, what
scheduling a multi objective reward does, and for that question the design is
controlled. The comparison against the
pretrained prior is the system level ablation, measuring the whole reward with
it on against it off under one pipeline. Isolating each component would need
separate runs per component, and the available compute went to depth on the
scheduling question instead. Component wise ablation and permutation of the
stage order remain future work.

\subsection{Policy optimisation}\label{sec:optim}

Sampling and scoring are pipelined, because a gradient step takes under a second
while scoring a batch takes far longer: each molecule is embedded with ETKDGv3,
relaxed with UFF and then docked, and docking is the slowest stage by a wide
margin, which is why the grid took about 169 hours of wall clock time for 12
runs. Molecules therefore reach the optimiser from an older policy than the one
being updated. That is the lag a distributed actor learner setup creates, and we
apply its standard remedy of reweighting each sample by a truncated ratio
against the behaviour policy $\pi_{\text{beh}}$ that generated it
\cite{espeholt2018impala},
\begin{equation}
\rho_i = \exp\!\Big(\mathrm{clip}\big(\log \pi_\theta(x_i)
- \log \pi_{\text{beh}}(x_i),\, -c,\, c\big)\Big), \qquad c = 0.7,
\label{eq:ratio}
\end{equation}
where the sequence log probabilities are the sums over tokens of the
renormalised distributions described with Eq.~\eqref{eq:policy}. The loss is the
pessimistic clipped objective of proximal policy optimisation
\cite{schulman2017ppo} over a REINFORCE style estimator
\cite{williams1992reinforce}, with the prior anchor and an entropy bonus
\cite{williams1991entropy},
\begin{equation}
\mathcal{L} = -\frac{1}{N}\sum_{i=1}^{N}
\min\!\big(\rho_i \hat A_i,\; \mathrm{clip}(\rho_i, 1{-}\epsilon, 1{+}\epsilon)\,
\hat A_i\big)
\;+\; \beta\, \widehat{\mathrm{KL}}_{k3}\!\left(\pi_\theta \,\|\, \pi_0\right)
\;-\; \eta\, \mathcal{H}[\pi_\theta],
\label{eq:loss}
\end{equation}
with $\epsilon = 0.2$, where $\widehat{\mathrm{KL}}_{k3}$ is the k3 estimator
\cite{schulman2020klapprox}, $\exp(\delta) - 1 - \delta$ with $\delta = \log
\pi_0 - \log \pi_\theta$. The ratio is taken against the behaviour policy and not
the prior; the prior enters only through the KL term. The advantage adds a batch
relative quality term to a baselined reward, and we set it out in full because
the second term is not standard,
\begin{equation}
\hat A_i = \mathrm{clip}\!\left[\;
\underbrace{\frac{R_i - b}{D}}_{\text{baselined reward}}
\;+\;
\underbrace{\;\zeta\,\frac{Q_i - \overline{Q}}{\mathrm{sd}(Q)}\;}
_{\text{batch relative quality}}
,\; -3,\; 3 \right], \qquad \zeta = 0.5,
\label{eq:adv}
\end{equation}
where $b$ is an exponential moving average, decay 0.9, of past batch mean
rewards, and $\overline{Q}$ and $\mathrm{sd}(Q)$ are taken over the valid,
scored molecules of the current batch alone. The division by $D$ that
Eq.~\eqref{eq:reward} writes into the reward is applied here instead, which is
identical because the baseline is linear in the reward and $D$ is constant
within a stage, and replayed molecules receive the first term only. We claim
nothing for the second term: no run sets $\zeta = 0$, so this design cannot
separate what it contributed, which Section~\ref{sec:limits} records.

The remaining settings are the learning rate $10^{-6}$, batch size 32, micro
batch 1, gradient clip 5.0, and a replay buffer that holds the 100 highest
reward molecules seen since the last stage switch and contributes at most eight
of the 40 sequences in an update, so the measured replay fraction is 0.20 in
every run. We clear both the baseline and the replay buffer at every stage
switch and at every adaptive objective introduction, so that no schedule carries
a stale baseline or a stale sample across a change in the reward.
Section~S1 of the supplementary information, which also holds the reference
tables S1 to S10 and figures S1 to S3 cited throughout, gives the reasoning
behind these choices: why both clips are present, the two approximations the KL term carries,
why the entropy bonus matters under a scalarised reward, and how
Eq.~\eqref{eq:adv} relates to REINFORCE and to group relative policy
optimisation. Figure~S1 shows one training step end to end, with each equation
at the point where it acts.

\subsection{Protocol}\label{sec:protocol}

Every run starts with a shared 75 step warmup in which the reward holds only
the validity and size terms. All four schedules therefore start from the same
policy, and no schedule pays for the early loss of valid syntax. After the
warmup come 450 more steps. The pre registration allowed the adaptive schedule to stop early, 100 steps after the last objective enters, and to run up to 700 post warmup steps if it needed them. Neither happened. It reached the full objective set at step 266, 257 and 307, so the early stop would have fallen at step 366, 357 and 407, but all four arms were run to the same length instead so that their windows are comparable, and the larger budget was never used. The last logged step is 525 on P0 and P1 and 524 on P2, a one step logging difference rather than a longer run (Table~S3).
Each step generates 32 molecules.

One run departs from this and the departure is in the figures, so we give it
here. A3 on P2 stopped at step 432 rather than 524. Its analysis window is
therefore steps 358 to 432 instead of 450 to 524, which is why its trajectory
ends early in Figure~\ref{fig:training} and why it contributes a different step
range to Table~\ref{tab:main}. That window also straddles step 375, where A3 switches on torsion strain and internal energy, so 17 of its 75 window steps predate the physical terms and 58 follow them. No other run has this property, and it works against A3 on P2 wherever the final window is used. Every window in the main results is the last 75 logged steps of its run, so the windows are equal in length even where they sit at different steps. Three comparisons use a shorter one and say so where they appear: Table~\ref{tab:priorfinal}, Section~\ref{sec:timing} and Section~\ref{sec:size} take the last 30 steps against warmup steps 0 to 9, because on the prior side only the warmup exists to draw on. Table~S3 lists the configured budget, the
last logged step and the window of all twelve runs, so the step counts quoted in
this section, in Figure~\ref{fig:training} and in Table~\ref{tab:main} can be
checked against each other.

We pre registered the design and later filed a dated amendment. The adaptive
milestone constant $k = 0.25$ came from an offline simulation on probe data
from a different seed, and we froze it before any production run. The grid is
four schedules by three pockets, which is 12 of the 16 runs we planned. The
fourth pocket, GSTP1\_HUMAN, was never run. A machine interruption is what ended the A3 run on P2 early, and on restarting it wrote step 432 six times; the repeated rows are dropped before any analysis. Across the twelve runs the policies generated 198,720 molecules, of which 164,932 were valid, and 129,927 produced a docked pose.

The study covers three pockets rather than the larger pocket sets used to
evaluate one shot generative models, because the question is different.
Benchmarking a generator asks how broadly it transfers, which needs many
pockets sampled shallowly: the common protocol generates one hundred molecules
per pocket and docks each once, roughly 10,000 docking evaluations in total.
Establishing what a reward schedule does needs the same pocket optimised
repeatedly under different conditions, and our 129,927 docked poses work out at about 43,300 per pocket. The design trades breadth for depth.
Generalisation across pocket families is a separate question and we do not
claim it.

We used large language model assistance while drafting this manuscript and
while writing the analysis and plotting scripts. The released code computed
every number reported here from the raw logs, and the authors checked those
numbers against the logs. No language model is an author.

\subsection{Evaluation}

The joint bar used for the yield measurement is: the string parses to a
molecule, the molecule docks, and its docking score is below $-7$~kcal/mol, its
QED above 0.5, its raw SA below 5, its torsion strain below 1.5 and its UFF
internal energy below 150~kcal/mol. All six conditions must hold at once. We
set the thresholds before the analysis, at the point where each property is
acceptable rather than as good as possible.

Unless stated otherwise, schedule level statistics use the final 75 steps of
each run, which is 2400 generated molecules per cell. The pretrained prior is represented by the warmup steps, during which the reward contains only the validity and size terms. The four arms of a pocket share the seed and the warmup reward, so their warmup molecules are identical and one arm is taken rather than four: steps 0 to 14 for the yield measurement, 480 molecules per pocket, and steps 0 to 9 for the property comparison. Every figure quoted in the text is computed from unrounded values and then rounded for printing, so a difference stated in the text can differ by one in the last digit from the same difference taken between two rounded table entries.
Validity is the share of generated
strings that parse to a molecule, and the docking rate is the share of valid
molecules that gave a pose.

Throughout this paper SA means the raw RDKit synthetic accessibility score, on
a scale of 1 to 10, where a lower value means easier synthesis. Papers in the
TargetDiff benchmark line report the normalised form $(10 - \text{SA})/9$
instead, where higher is better; our mean SA of 4.28 on P0 for the adaptive
schedule is 0.64 on that scale. We report SA as a property of the generated
molecules rather than as a synthesisability claim, because goal directed
optimisation is known to pull the SA score away from true synthesisability
\cite{gao2020synthesizability}. Ligand efficiency is the docking score divided
by heavy atom count, following Saturn \cite{guo2026saturn} and the wider
medicinal chemistry literature \cite{hopkins2014ligandefficiency}. Internal
diversity is one minus the mean pairwise Tanimoto similarity over Morgan
fingerprints of radius 2 and 2048 bits, computed on 800 molecules sampled from
the final window of each run. Published structure based diversity is computed
among the 100 molecules generated for a single pocket, so the two are the same
quantity over different sample sizes. The sample size does not move the value.
Mean pairwise Tanimoto estimates the same expected similarity whatever the
sample, so a smaller sample costs precision rather than shifting the figure, and
recomputing our diversity on repeated random subsamples of 100 molecules
reproduces the 800 molecule figure to within 0.0013 in every one of the twelve
cells, with a subsample standard deviation of 0.003 to 0.007. The two are
therefore comparable as printed.

Five measurements are external to the reward and are defined here because they
are not part of the training loop. PoseBusters 0.6.5 runs its \texttt{dock}
profile, which is all eighteen checks including the three that need the
receptor, and a pose is PB valid only when every check passes
\cite{buttenschoen2024posebusters}. PoseCheck 1.3.1 supplies two of its three
measurements: the steric clash count, which is the number of protein ligand atom
pairs closer than the sum of their van der Waals radii less 0.5~\AA, and the
strain energy, which is the UFF energy of the pose minus the energy of the same
molecule after a position constrained relaxation
\cite{harris2023posecheck}. Its third measurement, the ProLIF interaction
fingerprint, is not reported. ProLIF rebuilds the receptor's bonds from
interatomic distances and then rejects every residue of these four chain
receptors as fragmented, so the fingerprint cannot be computed on them. Neither
quantity we do report needs those bonds. The clash count reads only positions
and atomic numbers off the receptor and the strain energy never touches the
receptor at all, so both are computed from the protonated receptor read
directly with RDKit. Both tools run on the saved poses, which are the three best docking molecules
of each step; the same slice is taken for the prior and for all four schedules,
and Section~\ref{sec:limits} states what that costs.

Hypervolume is the volume of the region dominated by the non dominated front of
the normalised objective vector, with the all zeros corner as the reference
point. The normalising scale is the frozen prior percentile calibration of
Table~S1, fixed before training, so no part of it is chosen
from the results. We report it in two forms. The capped form uses the reward's
own normalisation, which clips at those bounds, so the volume is a fraction of
the unit hypercube. The uncapped form keeps the same bounds as the scale but
lets a molecule past the upper bound keep its margin, because the capped form
turns out to saturate. We give all six objectives, by Monte Carlo with the
sample count stated in the table, and the docking, QED and SA projection
exactly, the latter for comparability with the multi objective molecular design
literature. Hypervolume is never compared across pockets, because each pocket
has its own calibration.

Novelty is the maximum Tanimoto similarity of a generated molecule to the
corpus the backbone was pretrained on, over Morgan fingerprints of radius 2 and
2048 bits. That corpus is the 133\,200 CrossDocked ligands with SMILES in the
ligand pretraining database, so this is similarity to the training data and not
to any approved drug set. A molecule counts as novel at a maximum similarity of
0.4 or below, which is the threshold the Saturn protocol uses
\cite{guo2026saturn}.

With one seed per cell, the unit of analysis is the run and we have one run per
condition. We therefore report no step level significance tests. Step level
Mann Whitney tests on these runs give p values below $10^{-8}$, but steps within
a run are strongly autocorrelated and the test treats them as independent, so
those p values are not evidence about the schedules. We report two things
instead: the sign of the difference across three independent pockets, and
molecule level bootstrap intervals that show the variability inside a single
run. Every bootstrap interval here is a 2000 resample percentile interval over
molecules, and we label it as a within run interval wherever it appears.

\section{Results and discussion}\label{sec:results}

\subsection{What does the prior produce, and what does filtering cost?}\label{sec:cost}

The primary comparison in this study is internal. The near prior policy of the shared warmup, before any schedule applies, is evaluated through exactly the pipeline used for the trained policies: the same pockets, the same scoring code, the same docking
configuration and conformer generation, and the same joint bar. Because nothing
differs except the training, the comparison is free of the protocol mismatches
that make cross paper comparisons of generative models difficult, and it
measures precisely the quantity of interest, which is what the learned constraints add. We call it the prior throughout, but it is the policy inside warmup steps 0 to 14 rather than the pretrained checkpoint itself. The warmup reward already carries the validity and size terms, so validity is moving inside that window, and the comparison therefore understates what those two terms add and isolates what the other four do.

Measured that way, the prior is expensive to filter. Out of 480 molecules generated per pocket during the warmup, 1 passed the joint bar on P0 and 1 on P1, which is one in 480, and on P2 none passed at all (Table~\ref{tab:yield}). Each rate rests on a single molecule or on none, so the exact 95 percent interval around one in 480 is wide, 0.005 to 1.16 percent, which is one passing molecule per 87 generated at the optimistic end and per 18,959 at the pessimistic one. Nothing passing in 480 on P2 bounds that pocket at 0.62 percent, or one in 161, at the same confidence. The direction of the result does not depend on this precision; the exact rate does. That is not an artefact of an unusually weak prior.
The best de novo hit rate across the seventeen methods MolGenBench surveys, quoted in Section~\ref{sec:intro}, is 0.124 percent, which is of the same order as our prior's 0.21 and 0.21 percent on P0 and P1 \cite{cao2026molgenbench}. The two are not the same quantity, since their hit rate and our six condition joint bar test different things, so we read this only as a check that the prior's rate is not unusually low. The authors of our own backbone report a
2.1 percent success rate for their model without reinforcement learning fine
tuning, and conclude that the fine tuning is fundamental for the task
\cite{hu20253dmolformer}. A generator at this operating point hands the user a
filter with almost nothing behind it.

\begin{table}[tbp]
\caption{End to end yield. A molecule passes the joint bar only if it is valid and docks, with Vina below $-7$~kcal/mol, QED above 0.5, raw SA below 5, torsion strain below 1.5 and UFF internal energy below 150~kcal/mol. The prior row uses warmup steps 0 to 14 of one run per pocket, 480 molecules, during which the reward contains only the validity and size terms. The four arms share the seed and the warmup reward, so their warmup molecules are identical. The schedule rows use the final 75 steps. No molecule passed the bar on P2 under the prior, so that entry is a lower bound.}
\label{tab:yield}
\begin{tabular}{llrrrr}
\toprule
Pocket & Policy & Generated & Passing & Yield (\%) & Per passing \\
\midrule
P0 (BSD\_ASPTE) & pretrained prior & 480 & 1 & 0.21 & 480 \\
 & A1 flat & 2400 & 344 & 14.33 & 7.0 \\
 & A2 staged weights & 2400 & 375 & 15.62 & 6.4 \\
 & A3 staged pairs & 2400 & 375 & 15.62 & 6.4 \\
 & A4 adaptive & 2400 & 462 & 19.25 & 5.2 \\
\midrule
P1 (GLMU\_STRPN) & pretrained prior & 480 & 1 & 0.21 & 480 \\
 & A1 flat & 2400 & 325 & 13.54 & 7.4 \\
 & A2 staged weights & 2400 & 382 & 15.92 & 6.3 \\
 & A3 staged pairs & 2400 & 325 & 13.54 & 7.4 \\
 & A4 adaptive & 2400 & 464 & 19.33 & 5.2 \\
\midrule
P2 (GRK4\_HUMAN) & pretrained prior & 480 & 0 & 0.00 & $>$480 \\
 & A1 flat & 2400 & 244 & 10.17 & 9.8 \\
 & A2 staged weights & 2400 & 268 & 11.17 & 9.0 \\
 & A3 staged pairs & 2400 & 224 & 9.33 & 10.7 \\
 & A4 adaptive & 2400 & 500 & 20.83 & 4.8 \\
\bottomrule
\end{tabular}
\end{table}

\subsection{Does reinforcement learning with physical terms improve the policy?}\label{sec:gain}

\begin{figure}[tbp]
\centering
\includegraphics[width=\textwidth]{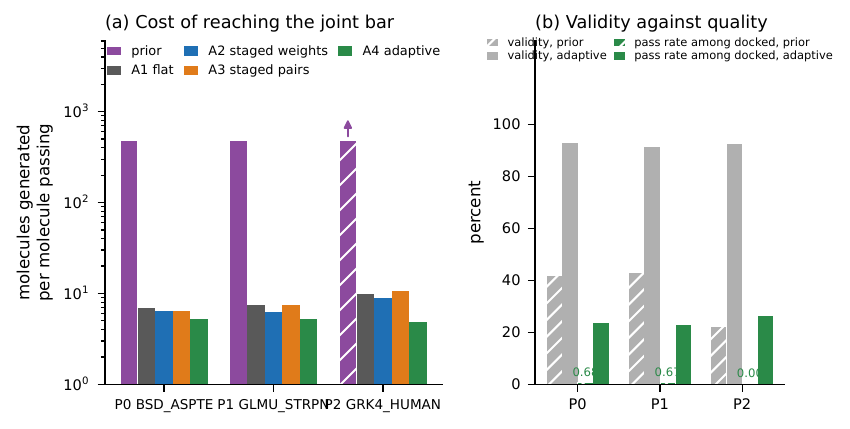}
\caption{Learned constraints raise end to end yield by about two orders of
magnitude. (a) Molecules generated per molecule meeting the joint bar, log
scale. The prior required 480 on P0 and P1; on P2 no passing molecule appeared in 480 samples, so that bar is a lower bound and is drawn hatched with an
arrow. (b) The same change decomposed into validity and the pass rate among
docked molecules, prior against the adaptive schedule, with the near zero prior
pass rates labelled. The gain is dominated by quality conditional on validity,
not by validity. Prior bars use 480 molecules per pocket from warmup steps 0 to 14 of one run; schedule bars use 2400 molecules from the final 75 steps.}
\label{fig:yield}
\end{figure}

\begin{figure}[tbp]
\centering
\includegraphics[width=\textwidth]{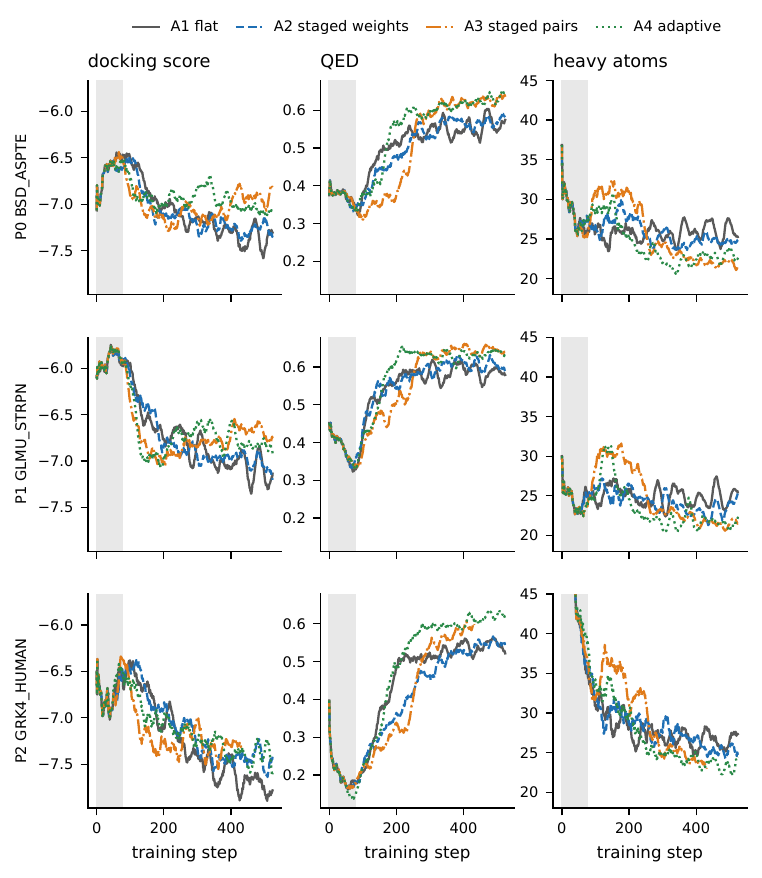}
\caption{Training dynamics for the four schedules on three CrossDocked2020 test
pockets, smoothed with a 15 step moving average. Docking score is in kcal/mol.
The x axis starts at step 0, so the grey band at the left is the shared warmup
and the improvement from the near prior policy is visible in the same picture
as the differences between schedules. The heavy atom panels are clipped at 45
atoms; the warmup mean starts near 68 atoms on P2. Each point summarises 32
generated molecules.}
\label{fig:training}
\end{figure}

Yield rose by about two orders of magnitude. The adaptively scheduled policy
produced one passing molecule per 5.2 generated on P0, 5.2 on P1 and 4.8 on P2,
against 480, 480 and more than 480 for the prior (Figure~\ref{fig:yield}a and
Table~\ref{tab:yield}). On P2 the change is from nothing found in 480 samples to one in every five. This is a statement about end to end yield, which is what
a practitioner pays for, and it is the quantity post hoc filtering cannot
improve, because filtering removes molecules rather than making better ones.
Figure~\ref{fig:training} shows the training trajectories that these
numbers summarise, with the shared warmup as the grey band on the left.

Yield on its own does not say which approach is cheaper, because training has to
be paid for first. The arithmetic is short. Docking is 92 percent of wall clock
in these runs, so docking calls are the unit of cost. A call is one QuickVina 2 invocation, which every valid molecule with an embedded conformer receives whether or not a pose comes back, and the grid made 162,534 of them. Filtering the prior pays 194.0 calls per molecule that clears the joint bar on P0 and 195.0 on P1. A trained policy pays its own run once, 14,193 and 13,962 calls for the adaptive schedule, and 4.79 and 4.71 calls per passing molecule after that.
Writing $C$ for the run and $d$ for the calls per passing molecule, the two
approaches meet at $C / (d_{\mathrm{prior}} - d_{\mathrm{trained}})$, which is
75 molecules on P0 and 73 on P1. Below that, filter the prior. Above it, train.
The crossing point moves very little across the four schedules, 73 to 76 on these two pockets, because it is set by the run cost and the prior's rate rather
than by the schedule.

P2 has no crossing point to compute, and that is the stronger case rather than a
gap in it. The prior cleared the joint bar zero times in 480 generated molecules, so its cost per passing molecule is not a finite number, and
filtering does not reach the target at this budget however long it runs. The
adaptive schedule reached it 500 times in 2400. Where the prior's pass rate is
zero the question is not which approach is cheaper.

Two costs are left out and both of them favour filtering. The gradient updates
are not counted, though they are the remaining 8 percent of wall clock. And the
run cost is paid once per pocket, so a campaign over many pockets pays it again
for each one unless the policy transfers between them, which these experiments
do not test.

No affinity was traded for the physical gains. Table~\ref{tab:priorfinal} and
Figure~S2 give every measured property before and after.
Torsion strain fell from 1.96, 2.57 and 3.46 to 0.98, 0.87 and 1.05, which is a
drop of 50, 66 and 70 percent. UFF internal energy fell from 190, 139 and
365~kcal/mol to 89, 81 and 117, a drop of 53, 42 and 68 percent. QED rose from
0.38, 0.42 and 0.22 to 0.61, 0.61 and 0.57, and raw SA fell from 6.13, 5.41 and
7.31 to 4.53, 4.32 and 5.02. Over the same period the mean docking score
improved by 0.13, 1.04 and 0.90~kcal/mol. The physical gains were not bought
with affinity, which is the claim a filter cannot make.

\begin{table}[tbp]
\caption{The pretrained prior against the trained policies, on every measured property. The prior column uses warmup steps 0 to 9 of one run per pocket, because the four arms share an identical warmup; the trained column pools the last 30 steps of the four runs. Both pass through the identical scoring pipeline, so the comparison is internal and nothing differs except the training. Steric clash and the activity prior move least consistently: clash falls 27 percent on P0 and 7 on P1 but rises 5 on P2, and the activity prior improves on P0 and P1 and worsens on P2. Clash is never rewarded.}
\label{tab:priorfinal}
\begin{tabular}{lrrrrrr}
\toprule
 & \multicolumn{2}{c}{P0 (BSD\_ASPTE)} & \multicolumn{2}{c}{P1 (GLMU\_STRPN)} & \multicolumn{2}{c}{P2 (GRK4\_HUMAN)} \\
\cmidrule(lr){2-3}\cmidrule(lr){4-5}\cmidrule(lr){6-7}
Property & prior & trained & prior & trained & prior & trained \\
\midrule
Validity & 0.37 & 0.93 & 0.40 & 0.94 & 0.19 & 0.92 \\
Torsion strain & 1.96 & 0.98 & 2.57 & 0.87 & 3.46 & 1.06 \\
UFF internal energy (kcal/mol) & 190 & 89 & 139 & 81 & 365 & 116 \\
Steric clash & 0.82 & 0.60 & 0.65 & 0.60 & 0.66 & 0.69 \\
QED & 0.38 & 0.61 & 0.42 & 0.61 & 0.22 & 0.57 \\
SA (raw) & 6.13 & 4.53 & 5.41 & 4.32 & 7.31 & 5.02 \\
Vina (kcal/mol) & -7.03 & -7.16 & -5.97 & -7.01 & -6.62 & -7.52 \\
Activity prior & -8.27 & -8.29 & -7.98 & -8.15 & -9.14 & -8.38 \\
Heavy atoms & 31.4 & 23.8 & 24.8 & 23.5 & 47.8 & 24.9 \\
\bottomrule
\end{tabular}
\end{table}

Two of the nine properties moved least, and least consistently, and we report them as such. The
activity prior went from $-8.27$, $-7.98$ and $-9.14$ to $-8.29$,
$-8.15$ and $-8.38$, improving by 0.17 on P1 and by 0.02 on P0, and moving the wrong way on P2. It is
the weakest objective in the system; it is ligand only and its calibrated range
was narrow. Steric clash fell on P0 and P1 and rose slightly on P2, from 0.66
to 0.69. We return to steric clash in Section~\ref{sec:hacking}, where its
behaviour does useful work.

The policy also reduced molecular size, from 31.4, 24.8 and 47.8 heavy atoms in
the prior to between 23.5 and 24.9, bringing it inside the 18 to 38 atom window
that the size term rewards. On P2 the prior was generating molecules far above the window rather than below it, which is the opposite of what one might assume; on P0 and P1 the prior mean was already inside it. Larger
molecules are not inherently worse, but most are not drug like: drug likeness
scores fall, synthetic accessibility worsens and conformational strain rises as
molecules grow, and all three of those move in the measured direction here.
Size also interacts with the affinity oracle, which we return to in
Section~\ref{sec:size}.

\subsection{Is the gain only validity?}

The obvious objection is that reinforcement learning fixed SMILES syntax and
nothing else. The decomposition says otherwise. Validity rose from 41.9, 42.9
and 22.1 percent under the prior, over warmup steps 0 to 14, to 92.6, 91.3 and
92.3 percent under the adaptive schedule over its final 75 steps, a factor of
2.2, 2.1 and 4.2. Those are the windows of Table~\ref{tab:yield}.
Table~\ref{tab:priorfinal} uses a shorter pair, warmup steps 0 to 9 against the
last 30 steps, and over those it reports the same quantity as 0.37, 0.40 and 0.19 for the prior against 0.93, 0.94 and 0.92 pooled across the four schedules. The two sets
agree on direction and differ only in window, and neither corrects the other.
Over the same change, the pass
rate among molecules that actually docked rose from 0.68, 0.67 and 0.00 percent
to 23.52, 22.76 and 26.33 percent, a factor of about 35 on P0 and 34 on P1, and
from zero on P2 (Figure~\ref{fig:yield}b). The yield gain is dominated by
quality conditional on validity, not by validity. The policy learned the
physics and the property constraints, not only the grammar.

One qualification belongs with those figures. Both the prior and the trained
policies are sampled through the constrained decoder of
Eq.~\eqref{eq:policy}, so 41.9 percent is what a masked decoder leaves
unparseable rather than what an unconstrained one would. The comparison is fair,
since only the parameters differ across it, but the absolute values are specific
to this sampler and should not be read against validity rates reported for free
running generation.

A reader will reasonably ask which of the three validity conditions the invalid
strings fail, since the decoder already masks characters that cannot continue a
legal string and outright parse failures should therefore be uncommon. We cannot
answer it from these runs. The per step metrics record only the valid and the
total count, the per molecule log writes an empty string and a null atom count
for every invalid sample, and no policy checkpoint was kept, so the token
budget, the parse and the atom count branches cannot be separated after the
fact. The mechanism we would expect is that the untrained policy writes long
strings and that a string which does not close within the 200 token budget is
counted invalid, which fits the molecules shrinking as training proceeds, but we
report that as an expectation and not as a measurement.

The step after validity does decompose, and we give it because it is the part we
can see. Over all twelve runs 198,720 generated strings give 164,932 valid molecules, 83.0 percent, and 129,927 of those produce a pose, 78.8 percent of the valid ones. The 35,005 that do not divide into 32,607 for which docking returned no pose and 2,398 whose conformer embedding failed. Docking was therefore invoked 162,534 times, on every valid molecule whose conformer embedded. Neither the ligand
preparation step nor the docking timeout ever fired.

\subsection{Does the schedule matter, independently of the weight budget?}\label{sec:timing}

A1 and A2 optimise the same six objectives on the same total weight, because
A1's fixed vector is the arithmetic mean of A2's three stage vectors to three
decimal places and both vectors sum to exactly 1.000
(Table~\ref{tab:weights}). They differ only in when the weight is spent. Over the last 30 steps, on all valid molecules rather than the docked ones Table~\ref{tab:main} reports, A2 is better than A1 on synthetic accessibility
on all three pockets, 4.81 to 4.63, 4.80 to 4.49 and 5.37 to 5.11; better on
steric clash on all three, 0.649 to 0.642, 0.780 to 0.608 and 0.799 to 0.703;
and better on QED on all three, 0.563 to 0.581, 0.584 to 0.593 and 0.531 to
0.547. On torsion strain and internal energy A2 is better on two pockets of
three. Because the weight budget is identical by construction, the timing of
objective introduction contributes to these differences on its own. The rounding in the control is 0.000333 in weight units, against score gaps of 0.007 to 0.303. The two are not the same units, so we report the rounding rather than convert it. No
single arm could establish the point, and without A2 the gain would be
attributable to extra total weight on the physical terms.

\subsection{Which schedule works best, and is the ordering consistent?}\label{sec:ranking}

The adaptive schedule gave the highest yield on all three pockets: 19.25, 19.33
and 20.83 percent of generated molecules passing the joint bar, against 14.33,
13.54 and 10.17 percent for the flat schedule (Table~\ref{tab:yield}). On P2 it
is 2.05 times the flat schedule. On the lighter composite criterion of docking
below $-7$~kcal/mol, QED above 0.5 and SA below 5, computed over docked
molecules, the adaptive schedule reaches 32.4, 25.3 and 33.2 percent against
26.4, 19.1 and 18.8 for the flat schedule, which are gaps of 5.9, 6.1 and 14.5
percentage points with within run bootstrap intervals of $[3.1, 8.8]$,
$[3.6, 8.7]$ and $[11.6, 17.2]$.

A4 gives the highest yield on all three pockets, but the ordering of A1, A2 and A3 below it is not consistent: across QED, SA, torsion strain, steric clash and ligand efficiency, 7 of the 15 property by pocket cells are strictly ordered A1 to A4 (Table~\ref{tab:main}, Figure~S3). The arms differ in more than one way at once, so we do not read them as a single graded dose. The trade off is visible in A3: it beats A2 on
SA and QED but is worse on raw docking, because its molecules are among the smallest of the four, the smallest on P0 and tied with A4 on P1.

\begin{table}[tbp]
\scriptsize
\setlength{\tabcolsep}{3pt}
\caption{Generation and scoring statistics over the final 75 post warmup steps of each run, one run per cell. Heavy atom count sits next to the docking columns because the two move together. Validity is the share of generated strings that parse to a molecule, and the docking rate is the share of those that gave a pose. All other columns are computed over docked molecules. SA is the raw RDKit score, where lower is better. LE is the docking score divided by heavy atom count. Succ. is the percentage of docked molecules with Vina below $-7$~kcal/mol, QED above 0.5 and SA below 5, which is a lighter criterion than the joint bar of Table~\ref{tab:yield}. The A3 run on P2 stopped at step 432 rather than 524, so its window is steps 358 to 432. Pockets are P0 (BSD\_ASPTE), P1 (GLMU\_STRPN) and P2 (GRK4\_HUMAN); schedules are A1 flat, A2 staged weights, A3 staged pairs and A4 adaptive.}
\label{tab:main}
\begin{tabular*}{\textwidth}{@{\extracolsep\fill}llrrrrrrrrrrrr}
\toprule
Pocket & Schedule & Val. & Dock & $\bar d$ & med. $d$ & $d_{10}$ & $\bar h$ & LE & QED & SA & Tor. & Ster. & Succ. \\
 & & & rate & \multicolumn{3}{c}{(kcal/mol)} & (atoms) & & & & & & (\%) \\
\midrule
P0 & A1 & 0.934 & 0.851 & -7.34 & -7.30 & -8.40 & 25.0 & -0.3041 & 0.582 & 4.77 & 1.01 & 0.603 & 26.4 \\
 & A2 & 0.927 & 0.891 & -7.26 & -7.20 & -8.30 & 24.3 & -0.3101 & 0.580 & 4.60 & 1.01 & 0.598 & 27.2 \\
 & A3 & 0.935 & 0.872 & -6.93 & -6.90 & -7.90 & 21.7 & -0.3271 & 0.637 & 4.26 & 0.89 & 0.532 & 26.8 \\
 & A4 & 0.926 & 0.884 & -7.08 & -7.00 & -8.00 & 22.5 & -0.3237 & 0.642 & 4.28 & 0.83 & 0.560 & \textbf{32.4} \\
\midrule
P1 & A1 & 0.932 & 0.883 & -7.12 & -7.10 & -8.20 & 24.7 & -0.2989 & 0.590 & 4.75 & 0.97 & 0.705 & 19.1 \\
 & A2 & 0.951 & 0.898 & -7.06 & -7.10 & -8.10 & 23.6 & -0.3088 & 0.607 & 4.48 & 0.92 & 0.618 & 21.9 \\
 & A3 & 0.925 & 0.904 & -6.70 & -6.70 & -7.64 & 21.3 & -0.3226 & 0.650 & 4.08 & 0.84 & 0.556 & 18.4 \\
 & A4 & 0.913 & 0.930 & -6.86 & -6.90 & -7.90 & 21.3 & -0.3303 & 0.640 & 3.95 & 0.68 & 0.486 & \textbf{25.3} \\
\midrule
P2 & A1 & 0.920 & 0.842 & -7.73 & -7.60 & -9.30 & 25.3 & -0.3186 & 0.557 & 5.22 & 1.02 & 0.752 & 18.8 \\
 & A2 & 0.928 & 0.840 & -7.44 & -7.30 & -8.90 & 24.1 & -0.3214 & 0.563 & 5.04 & 1.17 & 0.662 & 19.6 \\
 & A3 & 0.911 & 0.816 & -7.30 & -7.20 & -8.70 & 22.8 & -0.3292 & 0.601 & 4.94 & 1.23 & 0.601 & 20.2 \\
 & A4 & 0.923 & 0.857 & -7.42 & -7.40 & -8.62 & 22.4 & -0.3391 & 0.635 & 4.64 & 0.79 & 0.618 & \textbf{33.2} \\
\botrule
\end{tabular*}
\end{table}

Hypervolume gives the same comparison as one number per cell, and it confirms
the large effect while staying ambiguous about the small one
(Table~S4). The gap between the prior and the trained
policies is wide on every pocket. In the uncapped six objective form it runs
from 0.890 to between 1.771 and 2.245 on P0, from 0.624 to between 1.416 and
1.644 on P1, and from 0.606 to between 2.361 and 2.572 on P2. The ordering
among the four schedules is weaker. The capped form puts the adaptive schedule
first on all three pockets, at 0.988, 0.963 and 0.989, but all twelve trained
values lie between 0.910 and 0.989, and the three objective projection reaches
1.000 exactly in four cells, where it can no longer separate anything. That
saturation is why the uncapped form is reported beside it. The uncapped form
puts the adaptive schedule first on P1 and P2 and the staged weight schedule
first on P0, so it does not place the four schedules in the same order as the yield, which puts A4 first on every pocket. What hypervolume does add is a different
reading of how the adaptive schedule gains. Its non dominated front is the
smallest of the four, at 143, 224 and 139 points against up to 343 for the staged pair schedule (Table~S4), and yet its dominated volume is the largest on two
pockets. It concentrates molecules in a good region instead of spreading them
along the front, which is the same behaviour its internal diversity shows.

One metric runs the other way, and we report it rather than omit it. Internal
diversity is 0.863, 0.850 and 0.878 for the flat schedule against 0.854, 0.829
and 0.865 for the adaptive one, so the flat schedule is marginally more diverse
on all three pockets. The gap is small and consistent. All four schedules sit
above the published values for structure based models computed on the
CrossDocked protocol, which are 0.72 for TargetDiff, 0.69 for Pocket2Mol, 0.68
for DecompDiff and 0.72 for MolCRAFT \cite{qu2024molcraft}, and every run gave
100 percent unique SMILES in its final window, so nothing in the grid collapsed
to a single mode.

Novelty settles a question that any sequence model trained on ligands has to
answer. Table~S5 reports the maximum Tanimoto similarity of each
generated molecule to the 133\,200 ligand pretraining corpus. The median lies
between 0.211 and 0.267 in every trained cell, and between 94.2 and 100 percent of
molecules fall at or below the 0.4 threshold, so the policy is not reproducing
its training data. Training does shift the distribution, and it does so in
every cell. The median similarity rises above the prior's in all twelve, from
0.200 to between 0.224 and 0.248 on P0, from 0.221 to between 0.233 and 0.267
on P1, and from 0.173 to between 0.211 and 0.224 on P2. The novel fraction
falls in nine of the twelve. The adaptive
schedule has the highest median similarity to the corpus on all three pockets,
and on two of the three it is also the least novel of the four, at 94.2 percent
novel on P1 against 99.0 for the flat schedule. On P0 the least novel arm is
the staged pair schedule at 96.2 percent, which is 0.8 points below the
adaptive one. This runs the same way as internal diversity and we read it the same
way. Reward pressure moves the policy into a narrower region that the corpus
also covers, and the adaptive schedule applies that pressure hardest. The
effect is small in absolute terms, because the least novel cell of the grid is
still 94 percent novel at the published threshold.

\subsection{Is the comparison between schedules confounded by size?}\label{sec:size}

\begin{figure}[tbp]
\centering
\includegraphics[width=\textwidth]{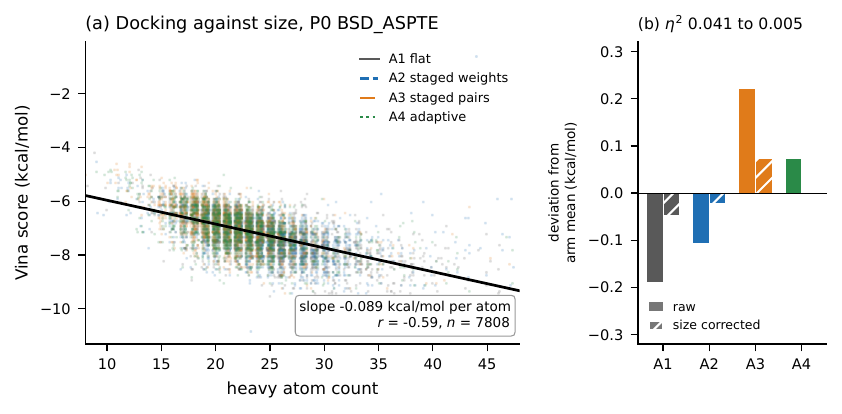}
\caption{The flat schedule's raw docking advantage is a size effect. (a) Vina
score against heavy atom count for all docked molecules from the final 75 steps
on pocket P0, coloured by schedule, with the pooled linear fit. Points are
jittered horizontally by up to 0.35 atoms. (b) Mean Vina score by schedule
before and after subtracting the per pocket fit, plotted as deviation from the
schedule mean on one axis scale. The right hand group is allowed to look flat,
which is the point: the variance explained by schedule falls from 0.041 to
0.005.}
\label{fig:size}
\end{figure}

The flat schedule has the best raw docking score on all three pockets, at
$-7.34$, $-7.12$ and $-7.73$~kcal/mol against $-7.08$, $-6.86$ and $-7.42$ for
the adaptive one, which runs against the yield result and needs checking. Its
molecules are also 2.5 to 3.4 heavy atoms larger. Pooling all docked molecules
from the final window of all four schedules and regressing docking score on
heavy atom count gives slopes of $-0.089$, $-0.100$ and $-0.122$~kcal/mol per
atom, with Pearson correlations of $-0.59$, $-0.65$ and $-0.70$ over 7808, 8073
and 7541 molecules (Figure~\ref{fig:size}). Multiplying each slope by the size
difference predicts 0.22, 0.34 and 0.36~kcal/mol, against observed gaps of
0.26, 0.26 and 0.31~kcal/mol.

Subtracting the per pocket fit confirms it. Writing $d_i = \alpha_\tau +
\beta_\tau h_i + \varepsilon_i$ for pocket $\tau$ and defining the size
corrected score as the residual $r_i = d_i - (\hat\alpha_\tau + \hat\beta_\tau
h_i)$, the share of docking variance explained by the schedule falls from 0.041
to 0.005 on P0, from 0.043 to 0.010 on P1 and from 0.019 to 0.010 on P2. The
flat schedule's raw docking advantage is therefore a size effect, and it does
not contradict the yield result. The relationship runs the same way across
MolCRAFT's size stratified variants, reported in Section~\ref{sec:related}. Two caveats apply. The regression is fitted on the
policy's own output, so it describes the size to score relationship inside the
chemical space these runs occupy rather than a universal slope. And the plateau
in Eq.~\eqref{eq:size} applies no pressure against drift toward its upper end. Constraining
size therefore serves two purposes: it keeps the output in a drug like range,
and it makes the docking improvement reported above something other than
inflation.

The same subtraction belongs on the other properties, and for the same reason.
Internal energy is a sum over atoms and torsion strain is a sum over bonds, so
both fall when a molecule shrinks whatever its geometry, and QED and SA move
with size as well. The molecules did shrink, from 26.9, 21.5 and 32.3 heavy atoms over the prior window to 23.4, 23.3 and 23.9 over the trained one. Every number in this section is over docked molecules only, because the regression needs a docking score on both sides, which is why these means differ from the all valid means of Table~\ref{tab:priorfinal} and why P1 grows here and shrinks there.
Table~S6 applies the subtraction, and it splits the
properties into three that survive and one that does not.

Torsion strain survives almost untouched. The raw drop is 51.9, 67.7 and 63.5
percent, and the regression accounts for 3.5 percent of it on P0, none of it on
P1 and 11.0 percent on P2. Docking improves more once size is held fixed, not
less, which is the same effect found above read in the other direction: on P0
the raw gain of 0.13~kcal/mol becomes a residual gain of 0.41, because the
trained molecules are smaller and smaller molecules dock worse. QED and SA keep
a clear residual gain on all three pockets, $+0.166$, $+0.200$ and $+0.142$ on
QED and $-0.918$, $-1.027$ and $-0.599$ on SA, though size does account for 22
to 61 percent of their raw change on P0 and P2.

Internal energy does not survive, and we say so. Size accounts for 69.2 percent
of the raw drop on P2 and 28.8 percent on P0. The statement that internal
energy fell by 42 to 68 percent is true of the raw quantity and misleading as a
statement about geometry on those two pockets. P1 is the exception that shows
the effect is not only shrinkage: there the molecules grew slightly, from 21.5
to 23.3 atoms, and internal energy still fell by 23.8 percent.

The ranking between schedules needs the same check, because the schedules do not
generate equally sized molecules. Mean heavy atom count runs from 21.3 for the
adaptive schedule on P1 to 25.3 for the flat one on P2. Panel (b) of
Table~S6 compares the arms on the residual. On torsion
strain the adaptive schedule is first on all three pockets, raw and corrected.
On QED it is first on P0 and P2 both ways, with the staged pair schedule first
on P1 both ways. On SA it is first on the residual on all three, which on P0 is
a change from the raw ranking in its own favour. Internal energy is again the
exception: the adaptive schedule leads the raw mean on P1 and P2 but not the
residual, where the staged weight schedule leads on P1 and the flat one on P2.
For three of the four properties the ordering is therefore not a size ordering
with schedule labels on it, and for internal energy it is, so we draw no
conclusion about schedules from internal energy.

\subsection{Is the reward grading its own homework?}\label{sec:hacking}

Every physical number reported so far is also a term in the reward, so the
question is fair. Steric clash answers it, because it is the one measured property the reward
never receives. It still separates the schedules. Over the final
75 step window (Table~\ref{tab:main}) the flat schedule ends at 0.705 on P1
and the adaptive one at 0.486, and all three scheduled arms are better than
the flat one on all three pockets. A quantity that is never rewarded improving anyway is consistent with the schedule changing real geometry rather than exploiting the objective, though the clash score is read off the same conformer as the rewarded strain and energy terms and is not size corrected. It says nothing about the binding site,
because this score is measured within the ligand and not against the pocket.
The external checks below are what address that question.

An external check is stronger still, because it applies someone else's
definition of a sound pose. PoseBusters and PoseCheck supply two
\cite{buttenschoen2024posebusters, harris2023posecheck}, and we ran both on the
saved poses.

PoseBusters is passed by a margin that training widens
(Table~\ref{tab:posebusters}). Pooling the three pockets, 75.6 percent of the
prior's poses are PB valid against 83.7 percent of the trained policies'. Pooled per pocket the gain holds, with one cell reversing: from 82.2 percent to between 84.9 and
93.3 on P0, from 71.1 to between 80.0 and 88.9 on P1, and from 72.7 to between
69.8 and 80.4 on P2. One cell of the twelve reverses, the staged pair schedule
on P2 at 69.8 percent, which is 2.9 points below that pocket's prior.
Table~S7 locates the failures. Twelve of the eighteen checks
pass on every pose in both groups. Of the six that ever fail, five are above
97 percent even for the prior, and one dominates: double bond flatness, at
79.7 percent for the prior and 85.3 percent after training. Non planar double
bonds are the one geometric defect this reward does not remove, and the reward
contains no term for them.

MolGenBench reports PB valid rates of 0.783 for MolCRAFT, 0.449 for PocketFlow,
0.388 for Pocket2Mol and 0.001 for FLAG on its CrossDocked test proteins
\cite{cao2026molgenbench}. Our rates are above all four and we claim nothing
from that, because three differences all push our number the same way. Their
denominator is every sampled molecule, while ours is the saved poses, which are
already valid and docked. Their poses are coordinates the model itself
generated, while ours come from redocking the generated SMILES with QuickVina
2, and redocking repairs geometry the model never had to get right. And our poses are the top of each batch rather than a random draw. What the table does support is the comparison down each column, where all
three differences apply equally to the prior and to the four schedules.

\begin{table}[tbp]
\caption{PoseBusters 0.6.5 on the saved poses, the \texttt{dock} profile, which applies all eighteen checks including the three that need the receptor. A pose is PB valid only if every check passes. The poses are the three best docking molecules of each step, so these rates describe the top of each batch rather than a random draw from it; the same slice is taken for the prior and for all four schedules, so the comparison down a column is internal and fair, while the absolute level is optimistic. The prior rows use the warmup poses of one run per pocket, the four arms having a byte identical warmup. None of these checks appears in the reward.}
\label{tab:posebusters}
\begin{tabular}{llrrr}
\toprule
Pocket & Policy & Poses & PB valid & Rate (\%) \\
\midrule
P0 (BSD\_ASPTE) & pretrained prior & 45 & 37 & 82.2 \\
 & A1 flat & 225 & 191 & 84.9 \\
 & A2 staged weights & 225 & 199 & 88.4 \\
 & A3 staged pairs & 225 & 210 & 93.3 \\
 & A4 adaptive & 225 & 205 & 91.1 \\
\midrule
P1 (GLMU\_STRPN) & pretrained prior & 45 & 32 & 71.1 \\
 & A1 flat & 225 & 180 & 80.0 \\
 & A2 staged weights & 225 & 195 & 86.7 \\
 & A3 staged pairs & 225 & 200 & 88.9 \\
 & A4 adaptive & 225 & 194 & 86.2 \\
\midrule
P2 (GRK4\_HUMAN) & pretrained prior & 33 & 24 & 72.7 \\
 & A1 flat & 225 & 173 & 76.9 \\
 & A2 staged weights & 225 & 174 & 77.3 \\
 & A3 staged pairs & 225 & 157 & 69.8 \\
 & A4 adaptive & 225 & 181 & 80.4 \\
\bottomrule
\end{tabular}
\end{table}

PoseCheck separates two quantities and they do not give the same answer
(Table~\ref{tab:posecheck}).

Strain energy mostly falls, and the badly strained tail falls further. The
median improves in eight of the twelve trained cells and the upper quartile
falls in eleven of them, so the worst poses get better even where the typical
pose does not move. The gain is largest where the prior was worst. On P2 the
prior's median is 68.5~kcal/mol and all four schedules beat it, the adaptive
one at 42.2. On P1 three of the four beat the prior's 40.7, again led by the
adaptive schedule at 31.2. P0 holds the reversal: the prior's median there is
37.4, already the lowest of the three pockets, and only the staged weight
schedule improves on it, at 32.5, while the adaptive schedule rises to 50.0.
This measurement therefore does not rank the schedules the way the internal
ones do, and it does not place the adaptive schedule first everywhere. It is
also not the same quantity as the torsion strain the reward uses, which is a
per torsion RDKit score and not a UFF energy difference, so the 50 to 70
percent drop reported earlier and this weaker, pocket dependent change are
measurements of different things.

The clash count moves the wrong way. Pooled over the three pockets the prior
averages 5.97 protein ligand contacts under the tolerance against 6.86 for the
trained policies, and eleven of the twelve trained cells sit above their
pocket's prior. The one exception is the adaptive schedule on P2, at 6.68
against 6.82. Molecular size does not explain this. The trained policies
produce smaller molecules than the prior on all three pockets, 23.5 to 24.9
heavy atoms against 31.4, 24.8 and 47.8 (Table~\ref{tab:priorfinal}), so there
are fewer ligand atoms available to make a contact and the count still rises.
Two things fit. The reward improves docking score by 0.13 to 1.04~kcal/mol, and
a pose that scores better sits deeper in the pocket, where mild van der Waals
overlap at a 0.5~\AA\ tolerance is part of what a tighter fit looks like. And
nothing in the reward opposes it, because the clash count our own pipeline logs
is never rewarded either. The two agree on P2, where ours rose from 0.66 to 0.69, but not on P0 or P1, where ours fell while PoseCheck's count rose. They are different quantities: ours
counts overlap within the ligand and PoseCheck's counts contact with the
receptor. PoseBusters points the other way,
as its minimum distance to protein check rises from 99.2 to 99.9 percent, but
the two tools are not in conflict. PoseBusters fails a pose when its single
worst contact is too short, while PoseCheck counts every contact under the van
der Waals sum, so a pose can lose its severe contacts and gain mild ones at the
same time. On the comparison between schedules the external count supports the
reading earlier in this section only in part, and we give the mean here because
the medians are too coarse to separate the arms. On P2 all three non flat
schedules have fewer clashes than the flat one, 7.11, 7.02 and 6.68 against
7.43. On P1 the staged pair and adaptive schedules do, 6.76 and 6.84 against
7.23, but the staged weight schedule does not, at 7.32. On P0 the flat schedule
has the fewest, 6.18 against 6.54 to 6.59. So the schedule ordering that our
own logged clash count gives is reproduced on one pocket, partly on a second
and reversed on the third.

Set beside published values the numbers look favourable, and we claim nothing
from them. PoseCheck reports a median strain energy of 102.5~kcal/mol for the
CrossDocked test set ligands themselves, and 194.9 for Pocket2Mol, the best of
the generative models it examined, against 1241.7 for TargetDiff and 1243.1 for
DiffSBDD \cite{harris2023posecheck}. Our trained medians run from 31.2 to 53.4.
The clash numbers show why none of this is a result. The central point of that
same paper is that redocking repairs geometry, and it gives the figures: mean
clashes fall from 5.62 to 2.98 for Pocket2Mol, from 9.08 to 5.79 for TargetDiff
and from 15.34 to 3.61 for DiffSBDD once the poses are redocked. Our poses are
redocked, with QuickVina 2, which is the program PoseCheck uses for that step,
so the redocked column is the only fair anchor, and against it our 6.86 is worse than all three. We make no claim of better pose geometry than
any model that generates coordinates directly.

\begin{table}[tbp]
\caption{PoseCheck 1.3.1 on the same poses. Strain energy is the UFF energy of the pose minus the energy of the same molecule after a position constrained relaxation, in kcal/mol; its distribution is heavy tailed, so for strain energy the table reports quartiles and never a mean, which is also why the published values it is set beside are medians. For clashes the mean is given as well, because the counts are small integers whose medians are too coarse to separate the schedules, and it is the mean the text quotes. Clashes are protein ligand atom pairs closer than the sum of their van der Waals radii less 0.5~\AA. The receptors were protonated once with hydride at pH~7 and the hydrogens relaxed. Neither quantity, as PoseCheck defines it, is rewarded. The reward's internal energy term is the UFF energy of the molecule's own relaxed conformer, not of the docked pose and not a difference against a relaxed pose, and the steric clash count the pipeline logs is never rewarded and is a different quantity again: it counts overlap within the ligand, not contact with the receptor.}
\label{tab:posecheck}
\footnotesize
\begin{tabular}{llrrrrrrrr}
\toprule
 & & & \multicolumn{3}{c}{Strain energy (kcal/mol)} & \multicolumn{3}{c}{Clashes} \\
\cmidrule(lr){4-6}\cmidrule(lr){7-10}
Pocket & Policy & Poses & P25 & median & P75 & P25 & median & P75 & mean \\
\midrule
P0 (BSD\_ASPTE) & pretrained prior & 45 & 26.2 & 37.4 & 85.7 & 3.0 & 5.0 & 6.0 & 5.04 \\
 & A1 flat & 225 & 21.4 & 42.3 & 74.0 & 4.0 & 6.0 & 8.0 & 6.18 \\
 & A2 staged weights & 225 & 18.9 & 32.5 & 58.3 & 4.0 & 6.0 & 8.0 & 6.58 \\
 & A3 staged pairs & 225 & 22.1 & 41.9 & 81.1 & 4.0 & 6.0 & 8.0 & 6.54 \\
 & A4 adaptive & 225 & 25.4 & 50.0 & 88.4 & 4.0 & 6.0 & 8.0 & 6.59 \\
\midrule
P1 (GLMU\_STRPN) & pretrained prior & 45 & 21.9 & 40.7 & 95.2 & 4.0 & 6.0 & 8.0 & 6.27 \\
 & A1 flat & 225 & 27.3 & 43.6 & 71.2 & 5.0 & 7.0 & 9.0 & 7.23 \\
 & A2 staged weights & 225 & 19.8 & 35.1 & 65.6 & 5.0 & 7.0 & 10.0 & 7.32 \\
 & A3 staged pairs & 225 & 21.9 & 39.5 & 63.1 & 4.0 & 6.0 & 9.0 & 6.76 \\
 & A4 adaptive & 225 & 19.3 & 31.2 & 59.2 & 5.0 & 6.0 & 9.0 & 6.84 \\
\midrule
P2 (GRK4\_HUMAN) & pretrained prior & 33 & 39.0 & 68.5 & 120.9 & 4.0 & 5.0 & 7.0 & 6.82 \\
 & A1 flat & 225 & 26.4 & 44.5 & 85.1 & 5.0 & 7.0 & 10.0 & 7.43 \\
 & A2 staged weights & 225 & 29.0 & 48.4 & 89.4 & 5.0 & 6.0 & 9.0 & 7.11 \\
 & A3 staged pairs & 225 & 32.9 & 53.4 & 116.7 & 5.0 & 6.0 & 9.0 & 7.02 \\
 & A4 adaptive & 225 & 22.4 & 42.2 & 73.2 & 4.0 & 6.0 & 8.0 & 6.68 \\
\bottomrule
\end{tabular}
\end{table}

\subsection{Do the per objective gradients conflict?}

Barely. Pairwise cosine similarity between per objective policy gradients,
logged every 25 steps and pooled over the three pockets, has a mean of 0.67 when
two objectives are active and rises through 0.72, 0.77 and 0.77 to 0.82 when all
six are (Table~S8). None of the 2538 pairs was negative. Since
objectives are added as a run proceeds, the rows carrying more active objectives
are also the later part of training in the staged arms, so the gradients agree
more as training goes on rather than less. The original motivation for a curriculum in
this setting was reward interference, and the data does not support strong
conflict. That reading needs a caveat, which we also put in the table caption.
In a scalarised single trajectory policy gradient, each per objective gradient
is a scalar reward times the same $\nabla_\theta \log \pi_\theta$, summed over a
batch, so a high cosine is partly a property of the estimator. The honest
statement is narrower: in this family of methods the objectives do not compete
over the direction of the update, they compete over where on the Pareto surface
the policy settles, which is why changing when they enter moves the operating
point.

\subsection{How do these molecules compare to published models?}

Not favourably on absolute affinity, and we do not claim otherwise.
Table~S10 gives published values for context. They were obtained
under different protocols, typically 100 pockets with 100 molecules each and
full redocking, and are reproduced from their source papers rather than
recomputed here, so they are not a controlled comparison and we draw no
superiority claim from them. We include them to show which properties the field
currently reports and which it does not. Our mean docking scores of $-6.70$ to
$-7.73$~kcal/mol sit well below the $-9.48$~kcal/mol Vina Dock that 3DMolFormer
reports \cite{hu20253dmolformer}, and our docking is a different measurement again, QuickVina 2 at exhaustiveness 4 on its own embedded and UFF relaxed conformer, not the one the strain terms use. Among the
molecules passing a stricter composite filter, the best single docking score is
$-9.4$~kcal/mol, which we report as a best case beside the mean and not instead
of it. Only the two 3DMolFormer rows report QED and SA at all. Against those, our QED of 0.635 to 0.642 is above both, 0.46 and 0.49, and our normalised SA of 0.60 to 0.67 sits above their 0.50 without reinforcement learning and below the 0.78 with it.
And the columns for torsional strain, internal energy, steric clash and
predicted activity are empty for every published row, because no source
paper in the table reports them. Those empty cells are the point, in a narrow
sense: these models are not evaluated on the quantities this paper optimises by
the papers that introduce them. Third parties do measure some of them.
PoseCheck reports strain energy and clash counts for two of these rows, the
CrossDocked reference and TargetDiff, along with four models this table does
not list, and Section~\ref{sec:hacking} sets our own poses beside those
values. Its
definitions are not the ones the reward uses, which is why the comparison
belongs there and not in this table.

\begin{figure}[tbp]
\centering
\includegraphics[width=\textwidth]{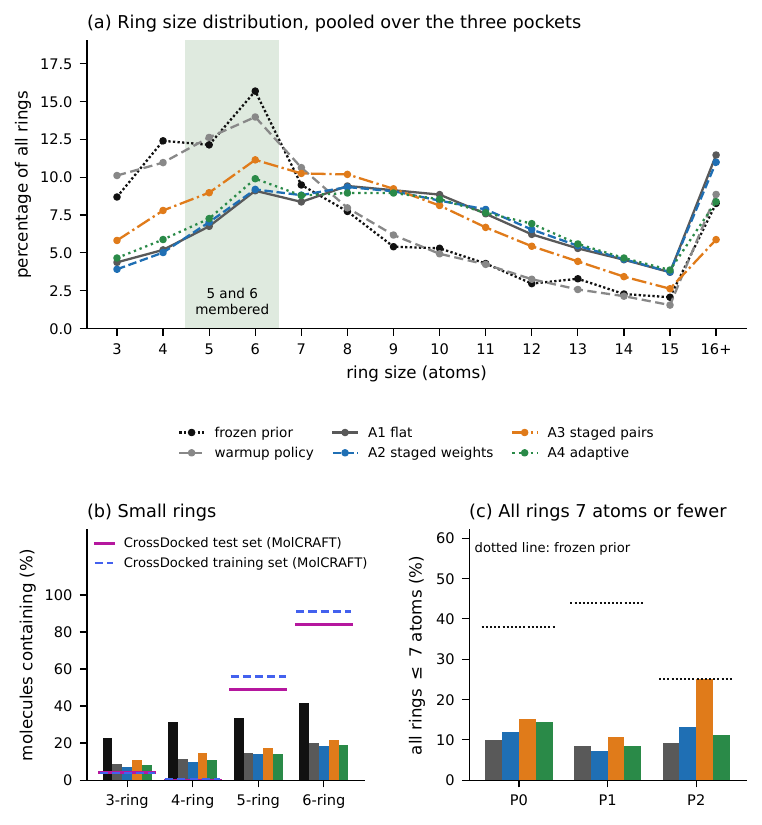}
\caption{Ring size distributions, the dominant chemical failure mode in this
system. (a) The pretrained prior already produces rings larger than six atoms
in most molecules, and reinforcement learning shifts the distribution further
from the five and six membered range rather than toward it, on every schedule.
Pooled over the three pockets, 600 frozen prior molecules, 16{,}292 warmup
molecules and between 6629 and 6806 valid molecules per schedule. (b)
Percentage of molecules containing a ring of each small size, against the
CrossDocked test and training set values reported in Table 1 of MolCRAFT
\cite{qu2024molcraft}. (c) Percentage of molecules whose rings are all seven
atoms or fewer, by schedule and pocket, with the frozen prior shown as a dotted
line. This comes from the generative prior rather than from the reward
schedule, and it limits the chemistry of all schedules in the same way.}
\label{fig:rings}
\end{figure}

The ring chemistry is the clearest limit on this system, and training moves it
the wrong way. Pooled over the three pockets, 72.2 percent of the prior's valid
molecules contain a ring larger than six atoms, against 90.6 to 94.8 percent after training, depending on the schedule (Figure~\ref{fig:rings}). Drug
molecules are built mostly from five and six membered rings: among the ring
containing reference molecules of the CrossDocked test set, MolCRAFT reports
that 84.0 percent carry a six membered ring and 49.0 percent a five membered
one \cite{qu2024molcraft}. The direction is not in doubt and we state it plainly
rather than as a residual.

Two consequences follow and they point opposite ways. The first is the cost. On
the subset whose rings are all seven atoms or fewer, the share of docked molecules falls from 22.0, 55.9 and 41.7 percent under the prior to 12.0, 8.3 and 14.0 percent after training. Part of the average case improvement is
therefore bought by moving into large ring chemistry, and the portion of the
output a chemist would consider shrinks, on P1 by a factor of about seven.

The second is that inside that subset the improvement survives, and it survives
the size objection. Taking warmup steps 0 to 9 against the last 75 steps pooled over the four runs, which is the window Table~S9 reports arm by arm, and the same filter on both sides, mean docking goes from $-6.73$, $-5.50$ and $-6.18$ to $-6.90$, $-5.87$ and $-6.34$~kcal/mol, QED from 0.453, 0.436 and 0.385 to 0.561, 0.564 and 0.567, and raw SA from 4.76, 4.49 and 5.41 to 3.64, 3.61 and 4.20, while the mean heavy atom count moves only from 20.5, 18.1 and 22.0 to 19.7, 19.1 and 19.9 (Table~S9).
Size is held almost fixed across this comparison, which the comparison over the
full output cannot claim. The docking gain here is 0.16 to 0.37~kcal/mol rather than the 0.13 to 1.04 measured over everything, so it is smaller, and it is not
a size artefact.

The claim that nothing was traded away is therefore too strong, and we withdraw
it in that form. What was traded is the proportion of conventional molecules,
not the quality of the conventional ones. Scheduling helps here as elsewhere
without coming near a fix: the staged pair schedule keeps the largest conventional share, 15.2, 10.8 and 25.1 percent of valid molecules against
10.0, 8.4 and 9.2 percent for the flat schedule.

The distribution is inherited rather than produced by the reward. The frozen
prior already shows it, and the reward contains no ring size term. SA and QED
penalise unusual ring systems only indirectly, through synthetic complexity and
the count of aromatic rings, and that indirect pressure was not enough to move
the distribution back. Reward shaping over these six objectives therefore
cannot correct the ring distribution, and what would correct it is a different
pretraining corpus or an explicit ring constraint. We report this as a finding
about the limit of reward shaping rather than as a defect of this particular
reward.

\subsection{Scope and limitations}\label{sec:limits}

Three limitations bound what these results can establish.

\emph{Replication across random seeds.} Each of the twelve runs uses a single
random seed, because the grid already took about 169 hours of wall clock time on
one machine with docking as the throughput bottleneck. The consequence is
specific. The comparison between the prior and the trained policies rests on one run per pocket on the prior side, because the four arms share the seed and the warmup reward and their warmup molecules are byte identical. The ranking between the schedules is a run level
comparison and does depend on seed count, so we report it as what happened in
this grid rather than as an established ordering, and the intervals we attach
describe within run variability only. Two things carry that ranking: it repeats
across three independent pockets, and A1 and A2 are matched by construction on
total weight, which removes the weight budget as an explanation without
removing run to run variation.

\emph{The adaptive gate is not separated from a fixed pace.} Ten of the fifteen
objective introductions came when the 40 step minimum phase expired with the
milestone already met, and on P1 the realised sequence is exactly a 40 step
timetable. The arm that would separate the two, one objective every 40 steps
with no test, was not run, so Section~\ref{sec:gate} reads A4's advantage as an
advantage of the schedule it produced rather than of the gating.

\emph{Provenance of the activity prior.} The activity prior is a
ligand only graph neural network that never receives the pocket. It was
pretrained on ChEMBL ligands and fine tuned on the PDBbind refined set, which
carries measured affinity labels. We cannot read the fine tuning set
directly, since PDBbind stopped being openly distributed in 2021, but the
criterion that decides membership is public and can be applied. The refined set
admits a complex only if its affinity was measured as a $K_d$ or a $K_i$, and
excludes complexes reported with an $\mathrm{IC}_{50}$ alone
\cite{liu2017pdbbind}. None of our three structures carries a $K_d$ or a $K_i$ in
the binding affinity annotations the RCSB PDB aggregates from BindingDB, Binding
MOAD and PDBbind: 2z3h and 4yhj carry no measured affinity at all, and 4aaw
carries one $\mathrm{IC}_{50}$ of 500~nM from BindingDB. On the refined set's own
criterion none of the three qualifies, so the fine tuning set is unlikely to
contain them. We report this as evidence rather than proof, because a missing
annotation is not the same as a missing measurement. The bound holds either way:
because the surrogate does not condition on the target, any overlap would bias
it toward PDBbind like chemistry in general rather than toward ligands for these
specific pockets. We also note that the surrogate appears both as a reward
component and among the reported metrics, and that it was the one objective that
did not improve materially over training, which argues against its having been
exploited.

Separately, all three pockets fall inside the training distribution of the
pretrained backbone's corpus, so these results do not speak to generalisation
across unseen protein families. We did not synthesise or assay any molecule,
the pockets are treated as rigid, and no ADMET or toxicity objective was
included, so the outputs are starting points rather than candidates. The two
pose level external checks carry a further bound. The poses they examine are
produced by redocking the generated SMILES with Vina, not emitted as
coordinates by the policy, so they test whether the molecule the policy writes
admits a physically sound docked pose and not how well the policy places atoms.
That is the right question for a sequence model and the wrong one for comparing
against a model that generates coordinates directly. The poses are also the
three best docking molecules of each step rather than a random draw, so the
absolute rates are optimistic, while the comparison between the prior and the
schedules takes the same slice throughout and is unaffected. Four components of the optimiser are common to all schedules and so held
constant rather than tested: the decoding support of Eq.~\eqref{eq:policy}, the
two ratio clips of Eqs.~\eqref{eq:ratio} and \eqref{eq:loss}, the replay buffer,
and the batch relative quality term of Eq.~\eqref{eq:adv}. Every number here was
produced with all four on and no run turned any of them off, so this study
neither supports nor refutes them. The batch relative term is the one we would
ablate first, being the only one we could not locate in prior work.

None of these bears on the central measurement, which is the change in the yield
of molecules meeting a joint physics, drug likeness and affinity criterion
between the pretrained prior and the trained policies. They do bound the
generality of the schedule comparison, and the ordering we report should be
treated as a hypothesis for a larger grid rather than a settled result.

\section{Conclusion}

We placed torsional strain, internal energy, docking, a learned ligand only activity
prior, drug likeness and synthetic accessibility inside the reward of a
pocket conditioned autoregressive policy, and compared four ways of scheduling
them on three CrossDocked2020 pockets. The pretrained prior produced one
molecule meeting a joint physics, drug likeness and affinity bar per 480 generated, and none in 480 samples on one pocket; after training the yield was one per 4.8 to 5.2 under the adaptive schedule and one per 6.3 to 10.7 under the other three, with torsional strain down 50 to 70 percent, docking score improving by 0.13 to 1.04~kcal/mol at the same time, and raw internal energy down 42 to 68 percent, of which size explains 28.8 percent on P0 and 69.2 percent on P2. Because two of the four schedules spend an
identical total weight budget by construction and still differ in outcome, the result is consistent with objective timing contributing independently of weight, on the one seed per cell this grid provides. Physical plausibility terms therefore belong in the training signal rather than in a downstream filter, with two qualifications. No arm removes the physical terms while keeping the rest, so what the grid shows is the gain from the whole six objective reward and not from those two terms on their own. And training only repays its own cost above about 73 to 76 passing molecules per pocket, so below that a practitioner should still filter the prior. Comparisons between reward schedules should also report mean heavy atom count alongside docking score.
These conclusions concern the gain from learned constraints and the comparison
between schedules, not absolute generative quality.

\backmatter

\bmhead{Supplementary information}

Appendix~A holds the supplementary material: the reasoning behind the policy optimisation choices, together with Tables~S1 to S10 and Figures~S1 to S3, all of which the main text cites by those numbers. The pre registration and its dated amendment are in the code repository.

\bmhead{Acknowledgements}

Not applicable.

\section*{List of abbreviations}

PB: PoseBusters; QED: quantitative estimate of drug likeness; RL:
reinforcement learning; RMSD: root mean square deviation; SA: synthetic
accessibility; SMILES: simplified molecular input line entry system; UFF:
universal force field.

\section*{Declarations}

\bmhead{Availability of data and materials}

All code is available at \url{https://github.com/AHmedaf123/curriculum-rl-ligand-design} under the MIT licence. This covers
the policy pretraining, the activity prior, the reward and its four schedules,
the analysis pipeline and the figure generation scripts. No policy checkpoint was kept during the grid, so there are no trained weights to distribute, and the per molecule logs are too large to ship; the released code regenerates both. Training the grid writes the logs, after which the analysis
in this paper is reproduced by running
\texttt{paper/scripts/ligandgpt\_analysis.py} followed by
\texttt{paper/scripts/make\_figures.py}. The five measurements that are external to the reward are reproduced by
\texttt{paper/scripts/external\_validation.py}, which writes every number it
reports to \texttt{paper/external\_numbers.json}; it needs the CrossDocked test
set receptors and the ligand pretraining database, both passed as command line
arguments. CrossDocked2020 is available from its own distribution
\cite{francoeur2020crossdocked}.

\bmhead{Competing interests}

The authors declare no competing interests.

\bmhead{Funding}

Not applicable.

\bmhead{Authors' contributions}

M.A. designed and implemented the reward schedules, the training pipeline and
the analysis code, ran the experiments, produced the figures and tables, and
wrote the manuscript. T.Z. supervised the work, advised on the experimental
design and on the framing of the claims, and revised the manuscript. Both
authors read and approved the submitted version.

\bmhead{Authors' information}

Not applicable.


\bibliography{references}

\begin{thebibliography}{55}
\providecommand{\natexlab}[1]{#1}
\providecommand{\url}[1]{{#1}}
\providecommand{\urlprefix}{URL }
\providecommand{\doi}[1]{\url{https://doi.org/#1}}
\providecommand{\eprint}[2][]{\url{#2}}
 \bibcommenthead

\bibitem[{Alhossary et~al.(2015)Alhossary, Handoko, Mu, and
  Kwoh}]{alhossary2015quickvina2}
Alhossary A, Handoko SD, Mu Y, et~al (2015) Fast, accurate, and reliable
  molecular docking with quickvina 2. Bioinformatics 31(13):2214--2216.
  \doi{10.1093/bioinformatics/btv082}

\bibitem[{Amiri and Nasirinia(2026)}]{amiri2026hybridmolgen}
Amiri S, Nasirinia F (2026) {HybridMolGen}: a hybrid diffusion and
  reinforcement learning framework for multi-objective molecular generation.
  Bioinformatics 42(5):btag170. \doi{10.1093/bioinformatics/btag170}

\bibitem[{Baillif et~al.(2024)Baillif, Cole, McCabe, and
  Bender}]{baillif2024genbench3d}
Baillif B, Cole J, McCabe P, et~al (2024) Benchmarking structure-based
  three-dimensional molecular generative models using {GenBench3D}: ligand
  conformation quality matters.
  {\href{https://arxiv.org/abs/2407.04424}{{arXiv:2407.04424}}}

\bibitem[{Bengio et~al.(2009)Bengio, Louradour, Collobert, and
  Weston}]{bengio2009curriculum}
Bengio Y, Louradour J, Collobert R, et~al (2009) Curriculum learning. In:
  Proceedings of the 26th International Conference on Machine Learning.
  Omnipress, pp 41--48, \doi{10.1145/1553374.1553380}

\bibitem[{Bickerton et~al.(2012)Bickerton, Paolini, Besnard, Muresan, and
  Hopkins}]{bickerton2012qed}
Bickerton GR, Paolini GV, Besnard J, et~al (2012) Quantifying the chemical
  beauty of drugs. Nat Chem 4(2):90--98. \doi{10.1038/nchem.1243}

\bibitem[{Bou et~al.(2024)Bou, Thomas, Dittert, Navarro, Majewski, Wang, Patel,
  Tresadern, Ahmad, Moens, Sherman, Sciabola, and De~Fabritiis}]{bou2024acegen}
Bou A, Thomas M, Dittert S, et~al (2024) {ACEGEN}: Reinforcement learning of
  generative chemical agents for drug discovery. J Chem Inf Model
  64(15):5900--5911. \doi{10.1021/acs.jcim.4c00895}

\bibitem[{Buttensch{\"o}n et~al.(2024)Buttensch{\"o}n, Morris, and
  Deane}]{buttenschoen2024posebusters}
Buttensch{\"o}n M, Morris GM, Deane CM (2024) {PoseBusters}: {AI}-based docking
  methods fail to generate physically valid poses or generalise to novel
  sequences. Chem Sci 15:3130--3139. \doi{10.1039/d3sc04185a}

\bibitem[{Cao et~al.(2026)Cao, Fan, Yu, Chen, Jiang, Sheng, Wang, Zeng, Luo,
  Teng, and Zheng}]{cao2026molgenbench}
Cao D, Fan J, Yu J, et~al (2026) Evaluating generative models for
  structure-based drug discovery from de novo design to lead optimization. Nat
  Commun 17(1):11281. \doi{10.1038/s41467-026-78105-8}

\bibitem[{Ciepli{\'n}ski et~al.(2023)Ciepli{\'n}ski, Danel, Podlewska, and
  Jastrz{\k{e}}bski}]{cieplinski2023dockwell}
Ciepli{\'n}ski T, Danel T, Podlewska S, et~al (2023) Generative models should
  at least be able to design molecules that dock well: A new benchmark. J Chem
  Inf Model 63(11):3238--3247. \doi{10.1021/acs.jcim.2c01355}

\bibitem[{Cremer et~al.(2024)Cremer, Le, No{\'e}, Clevert, and
  Sch{\"u}tt}]{cremer2024pilot}
Cremer J, Le T, No{\'e} F, et~al (2024) {PILOT}: Equivariant diffusion for
  pocket-conditioned de novo ligand generation with multi-objective guidance
  via importance sampling.
  {\href{https://arxiv.org/abs/2405.14925}{{arXiv:2405.14925}}}

\bibitem[{Dorna et~al.(2024)Dorna, Subhalingam, Kolluru, Tuli, Singh, Singal,
  Krishnan, and Ranu}]{dorna2024tagmol}
Dorna V, Subhalingam D, Kolluru K, et~al (2024) {TAGMol}: Target-aware
  gradient-guided molecule generation.
  {\href{https://arxiv.org/abs/2406.01650}{{arXiv:2406.01650}}}

\bibitem[{Ertl and Schuffenhauer(2009)}]{ertl2009sa}
Ertl P, Schuffenhauer A (2009) Estimation of synthetic accessibility score of
  drug-like molecules based on molecular complexity and fragment contributions.
  J Cheminform 1:8. \doi{10.1186/1758-2946-1-8}

\bibitem[{Espeholt et~al.(2018)Espeholt, Soyer, Munos, Simonyan, Mnih, Ward,
  Doron, Firoiu, Harley, Dunning, Legg, and Kavukcuoglu}]{espeholt2018impala}
Espeholt L, Soyer H, Munos R, et~al (2018) {IMPALA}: Scalable distributed
  deep-{RL} with importance weighted actor-learner architectures.
  {\href{https://arxiv.org/abs/1802.01561}{{arXiv:1802.01561}}}

\bibitem[{Francoeur et~al.(2020)Francoeur, Masuda, Sunseri, Jia, Iovanisci,
  Snyder, and Koes}]{francoeur2020crossdocked}
Francoeur PG, Masuda T, Sunseri J, et~al (2020) Three-dimensional convolutional
  neural networks and a cross-docked data set for structure-based drug design.
  J Chem Inf Model 60(9):4200--4215. \doi{10.1021/acs.jcim.0c00411}

\bibitem[{Fromer and Coley(2023)}]{fromer2023mooreview}
Fromer JC, Coley CW (2023) Computer-aided multi-objective optimization in small
  molecule discovery. Patterns 4(2):100678. \doi{10.1016/j.patter.2023.100678}

\bibitem[{Gao and Coley(2020)}]{gao2020synthesizability}
Gao W, Coley CW (2020) The synthesizability of molecules proposed by generative
  models. J Chem Inf Model 60(12):5714--5723. \doi{10.1021/acs.jcim.0c00174}

\bibitem[{Garc{\'i}a-Orteg{\'o}n et~al.(2022)Garc{\'i}a-Orteg{\'o}n, Simm,
  Tripp, Hern{\'a}ndez-Lobato, Bender, and
  Bacallado}]{garciaortegon2022dockstring}
Garc{\'i}a-Orteg{\'o}n M, Simm GNC, Tripp AJ, et~al (2022) {DOCKSTRING}: Easy
  molecular docking yields better benchmarks for ligand design. J Chem Inf
  Model 62(15):3486--3502. \doi{10.1021/acs.jcim.1c01334}

\bibitem[{Gaulton et~al.(2017)Gaulton, Hersey, Nowotka, Bento, Chambers,
  Mendez, Mutowo, Atkinson, Bellis, Cibri{\'a}n-Uhalte, Davies, Dedman,
  Karlsson, Magari{\~n}os, Overington, Papadatos, Smit, and
  Leach}]{gaulton2017chembl}
Gaulton A, Hersey A, Nowotka M, et~al (2017) The {ChEMBL} database in 2017.
  Nucleic Acids Res 45(D1):D945--D954. \doi{10.1093/nar/gkw1074}

\bibitem[{Guan et~al.(2023)Guan, Qian, Peng, Su, Peng, and
  Ma}]{guan2023targetdiff}
Guan J, Qian WW, Peng X, et~al (2023) {3D} equivariant diffusion for
  target-aware molecule generation and affinity prediction. In: Int. Conf.
  Learn. Represent.

\bibitem[{Guo et~al.(2022)Guo, Fialkov{\'a}, Arango, Margreitter, Janet,
  Papadopoulos, Engkvist, and Patronov}]{guo2022curriculum}
Guo J, Fialkov{\'a} V, Arango JD, et~al (2022) Improving de novo molecular
  design with curriculum learning. Nat Mach Intell 4(6):555--563.
  \doi{10.1038/s42256-022-00494-4}

\bibitem[{Guo et~al.(2026)Guo, Chen, GX-Chen, and Schwaller}]{guo2026saturn}
Guo J, Chen J, GX-Chen A, et~al (2026) Sample-efficient generative molecular
  design using memory manipulation. Nat Mach Intell 8(3):449--460.
  \doi{10.1038/s42256-026-01200-4}

\bibitem[{Harris et~al.(2023)Harris, Didi, Jamasb, Joshi, Mathis, Lio, and
  Blundell}]{harris2023posecheck}
Harris C, Didi K, Jamasb AR, et~al (2023) Benchmarking generated poses: How
  rational is structure-based drug design with generative models?
  {\href{https://arxiv.org/abs/2308.07413}{{arXiv:2308.07413}}}

\bibitem[{Harrison(2016)}]{harrison2016attrition}
Harrison RK (2016) Phase {II} and phase {III} failures: 2013--2015. Nat Rev
  Drug Discov 15(12):817--818. \doi{10.1038/nrd.2016.184}

\bibitem[{Hopkins et~al.(2014)Hopkins, Keser{\"u}, Leeson, Rees, and
  Reynolds}]{hopkins2014ligandefficiency}
Hopkins AL, Keser{\"u} GM, Leeson PD, et~al (2014) The role of ligand
  efficiency metrics in drug discovery. Nat Rev Drug Discov 13(2):105--121.
  \doi{10.1038/nrd4163}

\bibitem[{Hou(2025)}]{hou2025dpo}
Hou X (2025) De novo molecular design enabled by direct preference optimization
  and curriculum learning. ECML PKDD 2025,
  {\href{https://arxiv.org/abs/2504.01389}{{arXiv:2504.01389}}}

\bibitem[{Hu et~al.(2025)Hu, Liu, Chen, Zhao, Zhang, and
  Liu}]{hu20253dmolformer}
Hu X, Liu G, Chen C, et~al (2025) {3DMolFormer}: A dual-channel framework for
  structure-based drug discovery. In: Int. Conf. Learn. Represent.

\bibitem[{Karczewski et~al.(2025)Karczewski, Kaski, Heinonen, and
  Garg}]{karczewski2025expressivity}
Karczewski R, Kaski S, Heinonen M, et~al (2025) What ails generative
  structure-based drug design: Expressivity is too little or too much? In:
  Proc. 28th Int. Conf. Artif. Intell. Stat.

\bibitem[{Kotani(2026)}]{kotani2026adt}
Kotani T (2026) Atomic design transformer: Scaffold-conditioned {3D} molecule
  generation with {xTB}-verified reinforcement learning.
  \doi{10.5281/zenodo.20635985}, preprint

\bibitem[{Kumar et~al.(2026)Kumar, Pogaku, and Kim}]{kumar2026ret}
Kumar R, Pogaku V, Kim HW (2026) Reinforcement learning for de novo {RET}
  inhibitor design: potency-focused optimization and polypharmacological
  multi-parameter optimization against resistance mutations. J Cheminform
  18:159. \doi{10.1186/s13321-026-01274-7}

\bibitem[{Landrum and {RDKit contributors}(2026)}]{rdkit}
Landrum G, {RDKit contributors} (2026) {RDKit}: Open-source cheminformatics.
  \url{https://www.rdkit.org}, version 2024.03

\bibitem[{Leuschner and Palomino-Hernandez(2026)}]{leuschner2026scalarization}
Leuschner J, Palomino-Hernandez O (2026) The impact of reward scalarization and
  weight scheduling on optimization dynamics in multi-objective molecular
  design. J Cheminform 18:118. \doi{10.1186/s13321-026-01273-8}

\bibitem[{Liu et~al.(2021)Liu, Ye, van Vlijmen, IJzerman, and van
  Westen}]{liu2021drugex}
Liu X, Ye K, van Vlijmen HWT, et~al (2021) {DrugEx} v2: de novo design of drug
  molecules by pareto-based multi-objective reinforcement learning in
  polypharmacology. J Cheminform 13:85. \doi{10.1186/s13321-021-00561-9}

\bibitem[{Liu et~al.(2026)Liu, Liu, Zhou, Liu, Yang, Wang, Zang, Wang, and
  Zhang}]{liu2026drugrpg}
Liu Y, Liu S, Zhou J, et~al (2026) Integrating chemical priors and physical
  laws to mitigate hallucinations in structure-based drug design. Commun Chem
  9:356. \doi{10.1038/s42004-026-02115-2}

\bibitem[{Liu et~al.(2017)Liu, Su, Han, Liu, Yang, Li, and
  Wang}]{liu2017pdbbind}
Liu Z, Su M, Han L, et~al (2017) Forging the basis for developing
  protein-ligand interaction scoring functions. Acc Chem Res 50(2):302--309.
  \doi{10.1021/acs.accounts.6b00491}

\bibitem[{Loeffler et~al.(2024)Loeffler, He, Tibo, Janet, Voronov, Mervin, and
  Engkvist}]{loeffler2024reinvent4}
Loeffler HH, He J, Tibo A, et~al (2024) {Reinvent} 4: Modern {AI}-driven
  generative molecule design. J Cheminform 16:20.
  \doi{10.1186/s13321-024-00812-5}

\bibitem[{Luo et~al.(2021)Luo, Guan, Ma, and Peng}]{luo2021sbdd}
Luo S, Guan J, Ma J, et~al (2021) A {3D} generative model for structure-based
  drug design. In: Adv. Neural Inf. Process. Syst.

\bibitem[{Olivecrona et~al.(2017)Olivecrona, Blaschke, Engkvist, and
  Chen}]{olivecrona2017denovo}
Olivecrona M, Blaschke T, Engkvist O, et~al (2017) Molecular de-novo design
  through deep reinforcement learning. Journal of Cheminformatics 9:48.
  \doi{10.1186/s13321-017-0235-x}

\bibitem[{Qu et~al.(2024)Qu, Qiu, Song, Gong, Han, Zheng, Zhou, and
  Ma}]{qu2024molcraft}
Qu Y, Qiu K, Song Y, et~al (2024) {MolCRAFT}: Structure-based drug design in
  continuous parameter space. In: Proc. 41st Int. Conf. Mach. Learn.

\bibitem[{Schulman(2020)}]{schulman2020klapprox}
Schulman J (2020) Approximating {KL} divergence.
  \url{http://joschu.net/blog/kl-approx.html}, blog post

\bibitem[{Schulman et~al.(2017)Schulman, Wolski, Dhariwal, Radford, and
  Klimov}]{schulman2017ppo}
Schulman J, Wolski F, Dhariwal P, et~al (2017) Proximal policy optimization
  algorithms. {\href{https://arxiv.org/abs/1707.06347}{{arXiv:1707.06347}}}

\bibitem[{Segall(2012)}]{segall2012mpo}
Segall MD (2012) Multi-parameter optimization: Identifying high quality
  compounds with a balance of properties. Current Pharmaceutical Design
  18(9):1292--1310. \doi{10.2174/138161212799436430}

\bibitem[{Shao et~al.(2024)Shao, Wang, Zhu, Xu, Song, Bi, Zhang, Zhang, Li, Wu,
  and Guo}]{shao2024grpo}
Shao Z, Wang P, Zhu Q, et~al (2024) {DeepSeekMath}: Pushing the limits of
  mathematical reasoning in open language models.
  {\href{https://arxiv.org/abs/2402.03300}{{arXiv:2402.03300}}}

\bibitem[{Simm et~al.(2020)Simm, Pinsler, and
  Hern{\'a}ndez-Lobato}]{simm2020molgym}
Simm GNC, Pinsler R, Hern{\'a}ndez-Lobato JM (2020) Reinforcement learning for
  molecular design guided by quantum mechanics. In: Proc. 37th Int. Conf. Mach.
  Learn.

\bibitem[{Simonyan et~al.(2026)Simonyan, Abrahamyan, Abelyan, Fahradyan, and
  Khachatrian}]{simonyan2026pmodock}
Simonyan V, Abrahamyan L, Abelyan N, et~al (2026) {PMO-Dock}: A benchmark for
  structure-based molecular optimization.
  {\href{https://arxiv.org/abs/2610.19011}{{arXiv:2610.19011}}}

\bibitem[{Svensson et~al.(2024)Svensson, Tyrchan, Engkvist, and
  Haghir~Chehreghani}]{svensson2024diversity}
Svensson HG, Tyrchan C, Engkvist O, et~al (2024) Diversity-aware reinforcement
  learning for de novo drug design.
  {\href{https://arxiv.org/abs/2410.10431}{{arXiv:2410.10431}}}

\bibitem[{Thomas et~al.(2022)Thomas, O'Boyle, Bender, and
  de~Graaf}]{thomas2022ahc}
Thomas M, O'Boyle NM, Bender A, et~al (2022) {A}ugmented {H}ill-{C}limb
  increases reinforcement learning efficiency for language-based de novo
  molecule generation. J Cheminform 14:68. \doi{10.1186/s13321-022-00646-z}

\bibitem[{Thomas et~al.(2025)Thomas, Bou, and
  De~Fabritiis}]{thomas2025reinforcing}
Thomas M, Bou A, De~Fabritiis G (2025) {REINFORCE}-{ING} chemical language
  models in drug design.
  {\href{https://arxiv.org/abs/2501.15971}{{arXiv:2501.15971}}}

\bibitem[{Trott and Olson(2010)}]{trott2010vina}
Trott O, Olson AJ (2010) {AutoDock} {V}ina: Improving the speed and accuracy of
  docking with a new scoring function, efficient optimization, and
  multithreading. J Comput Chem 31(2):455--461. \doi{10.1002/jcc.21334}

\bibitem[{Varas~Pardo et~al.(2026)}]{varaspardo2026pockliggpt}
Varas~Pardo M, et~al (2026) {PockLigGPT}: Pocket-conditioned generative
  pretrained transformer for structure-based ligand design. J Chem Inf Model
  66(17):10847--10861. \doi{10.1021/acs.jcim.6c01980}

\bibitem[{Williams(1992)}]{williams1992reinforce}
Williams RJ (1992) Simple statistical gradient-following algorithms for
  connectionist reinforcement learning. Mach Learn 8:229--256.
  \doi{10.1007/BF00992696}

\bibitem[{Williams and Peng(1991)}]{williams1991entropy}
Williams RJ, Peng J (1991) Function optimization using connectionist
  reinforcement learning algorithms. Connection Science 3(3):241--268

\bibitem[{Xue et~al.(2026)Xue, Kudenko, and Khosla}]{xue2026deppa}
Xue Y, Kudenko D, Khosla M (2026) Fine-tuning pocket-aware diffusion models via
  denoising policy optimization.
  {\href{https://arxiv.org/abs/2605.17693}{{arXiv:2605.17693}}}

\bibitem[{Zheng et~al.(2026)}]{zheng2026beyondaffinity}
Zheng S, et~al (2026) Beyond affinity: A benchmark of {1D}, {2D} and {3D}
  methods reveals critical trade-offs in structure-based drug design.
  {\href{https://arxiv.org/abs/2601.14283}{{arXiv:2601.14283}}}

\bibitem[{Zhou et~al.(2025)Zhou, An, Liu, Shi, Zhang, Cao, Qu, and
  Qi}]{zhou2025rlpf}
Zhou Z, An S, Liu Z, et~al (2025) Guiding diffusion models with reinforcement
  learning for stable molecule generation.
  {\href{https://arxiv.org/abs/2508.16521}{{arXiv:2508.16521}}}

\bibitem[{Zhu et~al.(2023)Zhu, Wu, Hu, Yan, Hsieh, Hou, and
  Wu}]{zhu2023gflownet}
Zhu Y, Wu J, Hu C, et~al (2023) Sample-efficient multi-objective molecular
  optimization with {GFlowNets}. In: Adv. Neural Inf. Process. Syst.

\end{thebibliography}


\clearpage
\begin{appendices}

\setcounter{table}{0}
\setcounter{figure}{0}
\renewcommand{\thetable}{S\arabic{table}}
\renewcommand{\thefigure}{S\arabic{figure}}

\section{Supplementary information}\label{app:supp}

This appendix holds the reference tables and the optimiser detail of the main
text. Every number in it is produced by the same analysis script from the same
per molecule logs, and each caption stands on its own. Its tables and figures
are numbered S1 to S10 and S1 to S3, which are the numbers the main text cites
them by.

\subsection{Policy optimisation: the reasoning behind each choice}\label{sup:optim}

This section holds the justifications for the optimiser of Section~3.7, whose
equations and constants it does not repeat. What follows is why each is there.

\emph{Why the ratio is truncated twice.} Waiting for scores before every step
would leave the GPU idle for most of the run, so sampling and scoring are
pipelined and the parameters move on while a batch is in the oracle. A plain
policy gradient would treat those molecules as if they came from the current
policy. The remedy taken from distributed actor learner training is to reweight
each sample by the ratio of the two policies and to truncate that ratio, so a
stale sample with a small behaviour probability cannot dominate the update.
There are then two clips and they do different work. The inner one, inside the
loss, is the standard trust region: it removes the incentive to push a ratio
further once it has left the band. The outer one bounds the ratio itself at
$e^{\pm 0.7}$, which matters only on the branch the inner clip leaves open, a
ratio above $1+\epsilon$ paired with a negative advantage. We added it because
the unclipped ratio saturated in earlier runs.

\emph{What the KL term approximates.} The k3 estimator is non negative by
construction and lower in variance than the plain log ratio difference. It
carries two approximations. It is a mean over tokens averaged over sequences, so
$\beta$ multiplies a per token quantity, which anyone transferring the
coefficient should know. And it is evaluated on samples from $\pi_{\text{beh}}$
without the importance correction the policy term carries, which is usual
practice and is mild here only because the two clips keep the ratio in a narrow
band.

\emph{Why an entropy bonus under a scalarised reward.} Entropy regularisation
stops the search collapsing onto one output too early. It earns its place here
for a reason specific to a scalarised reward: the shortest route to a high
weighted sum is one scaffold that scores acceptably on every term, and that
policy is exactly the one our diversity measurements would then call degenerate.

\emph{Why the advantage has a second term.} The first term is a classical
baselined policy gradient, and on its own it is a weak signal under this reward.
$R_i$ mixes validity, size and quality, and early in a run the validity and size
terms carry most of its variance, so two molecules of very different chemistry
can earn nearly the same advantage. Standardising the quality term within the
batch restores a gradient along chemistry at such a step, and makes that part of
the signal invariant to the scale of $Q$, which shifts whenever an objective is
added or a stage switches, exactly the events this study manipulates.

The construction sits between two familiar ones. Subtracting a baseline from the
reward is the variance reduction of REINFORCE; standardising returns within a
group of samples drawn for one prompt and dropping the learned critic is the
move of group relative policy optimisation. The advantage used here keeps the baseline and standardises one component of the
reward rather than all of it. We did not find this combination described elsewhere and we claim nothing
for it: the study was not designed to test it, no run sets $\zeta = 0$, and
$\zeta$ was fixed before the production runs and never varied. It is stated
because it produced every number in the paper, and because the released code
would otherwise disagree with the equations.

\subsection{Reference tables and figures}

These are the exhibits the main text cites as Tables S1 to S10 and Figures S1 to
S3, in the order it cites them.

\begin{center}
\captionof{table}{Reward normalisation bounds, estimated once per pocket from at least 300 docked molecules sampled from the frozen prior and then held fixed for every run. $q^{5}$ and $q^{95}$ are the fifth and ninety fifth percentiles used in Eq.~(3). The mean, s.d.\ and $n$ columns describe the same sample but are not used in any reward: the adaptive milestone margin of Eq.~(9) uses $(q^{95} - q^{5})/3.29$, not the s.d.\ column, for the reason given with that equation.}
\label{tab:calibration}
\footnotesize
\begin{tabular}{llrrrrr}
\toprule
Pocket & Objective & $q^{5}$ & $q^{95}$ & mean & s.d. & $n$ \\
\midrule
P0 (BSD\_ASPTE) & Docking (kcal/mol) & -8.50 & -5.40 & -6.78 & 1.05 & 302 \\
 & Activity prior & -9.15 & -6.40 & -8.02 & 0.87 & 302 \\
 & QED & 0.12 & 0.79 & 0.42 & 0.21 & 302 \\
 & SA (raw) & 3.32 & 7.81 & 5.62 & 1.39 & 302 \\
 & Internal energy (kcal/mol) & 27.6 & 414.1 & 148.1 & 153.2 & 302 \\
 & Torsion strain & 0.08 & 4.21 & 1.93 & 1.29 & 302 \\
\midrule
P1 (GLMU\_STRPN) & Docking (kcal/mol) & -8.09 & -4.71 & -6.41 & 1.08 & 302 \\
 & Activity prior & -9.19 & -5.74 & -7.82 & 1.06 & 302 \\
 & QED & 0.17 & 0.82 & 0.50 & 0.20 & 302 \\
 & SA (raw) & 2.91 & 7.42 & 5.17 & 1.36 & 302 \\
 & Internal energy (kcal/mol) & 18.3 & 437.6 & 122.4 & 131.6 & 302 \\
 & Torsion strain & 0.46 & 4.71 & 2.22 & 1.27 & 302 \\
\midrule
P2 (GRK4\_HUMAN) & Docking (kcal/mol) & -9.40 & -4.28 & -7.27 & 1.66 & 300 \\
 & Activity prior & -8.77 & -6.60 & -8.04 & 0.73 & 300 \\
 & QED & 0.09 & 0.74 & 0.35 & 0.21 & 300 \\
 & SA (raw) & 4.45 & 8.49 & 6.68 & 1.23 & 300 \\
 & Internal energy (kcal/mol) & 29.8 & 610.7 & 224.2 & 198.5 & 300 \\
 & Torsion strain & 0.12 & 5.38 & 2.45 & 1.73 & 300 \\
\bottomrule
\end{tabular}
\end{center}

\begin{center}
\captionof{table}{Every objective introduction made by the adaptive schedule, with the arithmetic of Eq.~(9) that produced it. $\Delta$ is the measured improvement $\mathrm{MA}_{15}(f_j)_t - L_j$ of the objective that was already active, and $k\tilde\sigma_j$ is the margin it had to clear; both are in the raw units of that objective. The phase column is $t - t_j$, the steps since the previous introduction, counted from step 0 for the first row of each pocket. Of 15 introductions, 14 were triggered by the milestone and 1 by the 100 step ceiling; in 10 of the milestone cases the improvement was already in hand when the 40 step minimum phase expired, so the floor and not the test set the timing.}
\label{tab:milestones}
\begin{tabular}{llrrrrl}
\toprule
Pocket & Objective added & Step & Phase & $\Delta$ & $k\tilde\sigma_j$ & Trigger \\
 & & & (steps) & & & \\
\midrule
P0 & activity prior & 92 & 92 & 0.238 & 0.236 & milestone \\
 & QED & 146 & 54 & 0.213 & 0.209 & milestone \\
 & SA & 186 & 40 & 0.152 & 0.050 & milestone, floor \\
 & torsion strain & 226 & 40 & 0.419 & 0.342 & milestone, floor \\
 & internal energy & 266 & 40 & 0.515 & 0.314 & milestone, floor \\
\midrule
P1 & activity prior & 97 & 97 & 0.259 & 0.258 & milestone \\
 & QED & 137 & 40 & 0.439 & 0.262 & milestone, floor \\
 & SA & 177 & 40 & 0.125 & 0.049 & milestone, floor \\
 & torsion strain & 217 & 40 & 0.448 & 0.343 & milestone, floor \\
 & internal energy & 257 & 40 & 0.518 & 0.323 & milestone, floor \\
\midrule
P2 & activity prior & 100 & 100 & 0.216 & 0.389 & \textbf{forced} \\
 & QED & 140 & 40 & 0.257 & 0.165 & milestone, floor \\
 & SA & 180 & 40 & 0.145 & 0.049 & milestone, floor \\
 & torsion strain & 220 & 40 & 0.567 & 0.307 & milestone, floor \\
 & internal energy & 307 & 87 & 0.415 & 0.400 & milestone \\
\bottomrule
\end{tabular}
\end{center}

\begin{center}
\captionof{table}{Exact length of every run, so that the step counts quoted in Section~3.8, Figure~3 and Table~4 can be checked against one another. \emph{Configured} is the step budget the run was launched with and \emph{last step} is the last step it actually logged. Two runs were launched with a larger budget than the rest and all runs were stopped at about 525 steps for comparability; A3 on P2 ended early, at step 432. The analysis window is the last 75 logged steps of each run, which is why it differs between rows, and every comparison in the paper is made over windows of equal length.}
\label{tab:runlengths}
\begin{tabular}{llrrrr}
\toprule
Pocket & Schedule & Configured & Last step & Window & Hours \\
\midrule
P0 & A1 flat & 525 & 524 & 450--524 & 14.5 \\
 & A2 staged weights & 525 & 524 & 450--524 & 14.9 \\
 & A3 staged pairs & 525 & 524 & 450--524 & 16.6 \\
 & A4 adaptive & 775 & 525 & 451--525 & 13.9 \\
\midrule
P1 & A1 flat & 525 & 524 & 450--524 & 12.8 \\
 & A2 staged weights & 525 & 524 & 450--524 & 13.2 \\
 & A3 staged pairs & 525 & 524 & 450--524 & 13.2 \\
 & A4 adaptive & 775 & 525 & 451--525 & 11.7 \\
\midrule
P2 & A1 flat & 525 & 524 & 450--524 & 15.9 \\
 & A2 staged weights & 525 & 524 & 450--524 & 13.7 \\
 & A3 staged pairs & 525 & 432 & 358--432 & 11.5 \\
 & A4 adaptive & 525 & 524 & 450--524 & 17.2 \\
\bottomrule
\end{tabular}
\end{center}

\begin{center}
\captionof{table}{Dominated hypervolume of the normalised objective vector over the final window, against the all zeros corner as the reference point. The scale is the frozen prior percentile calibration of Table~\ref{tab:calibration}, fixed before training, so every arm of a pocket is measured on the same axes. The capped columns use the reward's own normalisation, which clips at those bounds, so the volume is a fraction of the unit hypercube; the uncapped columns keep the same bounds as the scale but let a molecule past the upper bound keep its margin, which is why they exceed one. $HV_6$ covers all six objectives and is a Monte Carlo estimate from 2\,000\,000 samples; $HV_3$ covers the docking, QED and SA projection and is exact. Front is the number of points on the six objective non dominated front. Hypervolume is not comparable across pockets, because each pocket has its own calibration. The prior rows use the warmup of one run per pocket. The A3 row on P2 was computed before the duplicated log rows of that run were removed, so its Scored and Front counts are about eight percent high; the hypervolumes themselves are unaffected, because repeated points add no volume.}
\label{tab:hypervolume}
\footnotesize
\begin{tabular}{llrrrrrr}
\toprule
 & & & & \multicolumn{2}{c}{Capped} & \multicolumn{2}{c}{Uncapped} \\
\cmidrule(lr){5-6}\cmidrule(lr){7-8}
Pocket & Policy & Scored & Front & $HV_6$ & $HV_3$ & $HV_6$ & $HV_3$ \\
\midrule
P0 (BSD\_ASPTE) & pretrained prior & 146 & 58 & 0.666 & 0.892 & 0.890 & 1.028 \\
 & A1 flat & 1906 & 233 & 0.982 & 1.000 & 2.056 & 2.156 \\
 & A2 staged weights & 1983 & 240 & 0.985 & 1.000 & 2.245 & 2.367 \\
 & A3 staged pairs & 1955 & 180 & 0.974 & 0.998 & 1.771 & 1.783 \\
 & A4 adaptive & 1964 & 143 & 0.988 & 1.000 & 2.057 & 1.913 \\
\midrule
P1 (GLMU\_STRPN) & pretrained prior & 149 & 78 & 0.544 & 0.859 & 0.624 & 1.002 \\
 & A1 flat & 1977 & 268 & 0.920 & 0.983 & 1.416 & 1.436 \\
 & A2 staged weights & 2050 & 342 & 0.917 & 0.978 & 1.462 & 1.466 \\
 & A3 staged pairs & 2007 & 343 & 0.910 & 0.981 & 1.464 & 1.500 \\
 & A4 adaptive & 2039 & 224 & 0.963 & 0.994 & 1.644 & 1.591 \\
\midrule
P2 (GRK4\_HUMAN) & pretrained prior & 43 & 25 & 0.489 & 0.756 & 0.606 & 0.803 \\
 & A1 flat & 1860 & 245 & 0.984 & 0.997 & 2.406 & 1.968 \\
 & A2 staged weights & 1872 & 164 & 0.979 & 0.993 & 2.361 & 1.868 \\
 & A3 staged pairs & 1910 & 219 & 0.970 & 0.988 & 2.462 & 1.892 \\
 & A4 adaptive & 1899 & 139 & 0.989 & 1.000 & 2.572 & 2.012 \\
\bottomrule
\end{tabular}
\end{center}

\begin{center}
\captionof{table}{Novelty against the corpus the backbone was pretrained on, which is 133\,200 CrossDocked ligands with SMILES. For each generated molecule the table takes the maximum Tanimoto similarity to that corpus over Morgan fingerprints, radius 2, 2048 bits, and reports the distribution of that maximum. Novel is the fraction at or below 0.4, which is the threshold the Saturn protocol uses. Molecules are a seeded draw of at most 500 unique valid SMILES per cell from the final window, and the prior rows draw the same number from the warmup window of one run per pocket. This is similarity to the training corpus, not to any approved drug set.}
\label{tab:novelty}
\begin{tabular}{llrrrr}
\toprule
 & & & \multicolumn{2}{c}{Max Tanimoto} & Novel \\
\cmidrule(lr){4-5}
Pocket & Policy & Molecules & median & P90 & (\%) \\
\midrule
P0 (BSD\_ASPTE) & pretrained prior & 195 & 0.200 & 0.256 & 99.5 \\
 & A1 flat & 500 & 0.224 & 0.311 & 97.4 \\
 & A2 staged weights & 500 & 0.231 & 0.312 & 98.0 \\
 & A3 staged pairs & 500 & 0.246 & 0.333 & 96.2 \\
 & A4 adaptive & 500 & 0.248 & 0.342 & 97.0 \\
\midrule
P1 (GLMU\_STRPN) & pretrained prior & 197 & 0.221 & 0.315 & 96.4 \\
 & A1 flat & 500 & 0.233 & 0.300 & 99.0 \\
 & A2 staged weights & 500 & 0.243 & 0.324 & 97.2 \\
 & A3 staged pairs & 500 & 0.256 & 0.350 & 96.6 \\
 & A4 adaptive & 500 & 0.267 & 0.369 & 94.2 \\
\midrule
P2 (GRK4\_HUMAN) & pretrained prior & 106 & 0.173 & 0.251 & 100.0 \\
 & A1 flat & 500 & 0.211 & 0.273 & 99.6 \\
 & A2 staged weights & 500 & 0.216 & 0.281 & 99.4 \\
 & A3 staged pairs & 500 & 0.219 & 0.273 & 99.4 \\
 & A4 adaptive & 500 & 0.224 & 0.293 & 99.0 \\
\bottomrule
\end{tabular}
\end{center}

\begin{center}
\captionof{table}{The size subtraction of Section~4.6 applied to the remaining properties. Internal energy sums over atoms and torsion strain sums over bonds, so both fall when a molecule shrinks whatever its geometry, and QED and SA also move with size. (a) Prior against trained on the windows of Table~3, with the property regressed on heavy atom count over the pooled rows of both sides; \emph{size share} is the percentage of the raw change that the regression accounts for, and a negative value means the change is larger once size is held fixed. (b) Schedule means on the residual over the final 75 steps, with the regression fitted over the pooled arms of a pocket; the pair in brackets marks the leading schedule on the raw mean and on the residual, and the two differ only where the raw ranking was a size ranking. Mean heavy atom count goes from 26.9, 21.5 and 32.3 over the prior window to 23.4, 23.3 and 23.9 over the trained one on P0, P1 and P2. Change (\%) is the fall in the raw quantity, $100(\mathrm{prior}-\mathrm{trained})/|\mathrm{prior}|$, so a positive entry means the value went down and a negative entry means it went up; QED and docking improve by going up, so they appear negative.}
\label{tab:sizecorrected}
\footnotesize
\begin{tabular}{llrrrr}
\toprule
\multicolumn{6}{l}{\emph{(a) prior against trained}} \\
Pocket & Property & Raw & Change (\%) & Residual & Size (\%) \\
\midrule
P0 & Torsion strain & 1.934$\to$0.931 & +51.9 & -0.991 & +1.2 \\
 & Internal energy & 158.3$\to$85.5 & +46.0 & -54.443 & +25.3 \\
 & QED & 0.402$\to$0.613 & -52.5 & +0.168 & +20.7 \\
 & SA (raw) & 5.840$\to$4.507 & +22.8 & -0.912 & +31.6 \\
 & Docking & -7.026$\to$-7.158 & -1.9 & -0.426 & -223.0 \\
\midrule
P1 & Torsion strain & 2.565$\to$0.829 & +67.7 & -1.754 & -1.0 \\
 & Internal energy & 102.5$\to$78.2 & +23.8 & -32.534 & -33.6 \\
 & QED & 0.435$\to$0.617 & -42.0 & +0.202 & -10.9 \\
 & SA (raw) & 5.117$\to$4.300 & +16.0 & -1.043 & -27.7 \\
 & Docking & -5.970$\to$-7.007 & -17.4 & -0.872 & +15.9 \\
\midrule
P2 & Torsion strain & 2.774$\to$1.019 & +63.3 & -1.620 & +7.7 \\
 & Internal energy & 175.8$\to$104.6 & +40.5 & -23.145 & +67.5 \\
 & QED & 0.331$\to$0.588 & -77.6 & +0.144 & +44.1 \\
 & SA (raw) & 6.477$\to$4.934 & +23.8 & -0.573 & +62.9 \\
 & Docking & -6.621$\to$-7.523 & -13.6 & -1.802 & -99.9 \\
\midrule
\multicolumn{6}{l}{\emph{(b) schedules on the residual}} \\
Pocket & Property & A1 & A2 & A3 & A4 \\
\midrule
P0 & Torsion strain (A4/A4) & +0.077 & +0.078 & -0.046 & \textbf{-0.107} \\
 & Internal energy (A2/A2) & -1.463 & \textbf{-13.695} & +8.281 & +7.004 \\
 & QED (A4/A4) & -0.009 & -0.019 & +0.007 & \textbf{+0.021} \\
 & SA (raw) (A3/A4) & +0.091 & +0.003 & -0.008 & \textbf{-0.083} \\
\midrule
P1 & Torsion strain (A4/A4) & +0.098 & +0.060 & -0.001 & \textbf{-0.154} \\
 & Internal energy (A4/A2) & +0.383 & \textbf{-4.646} & +6.130 & -1.735 \\
 & QED (A3/A3) & -0.010 & -0.004 & \textbf{+0.012} & +0.002 \\
 & SA (raw) (A4/A4) & +0.175 & +0.044 & -0.040 & \textbf{-0.173} \\
\midrule
P2 & Torsion strain (A4/A4) & -0.049 & +0.115 & +0.191 & \textbf{-0.245} \\
 & Internal energy (A4/A1) & \textbf{-18.580} & -9.591 & +28.443 & +0.918 \\
 & QED (A4/A4) & -0.010 & -0.020 & +0.000 & \textbf{+0.029} \\
 & SA (raw) (A4/A4) & +0.067 & +0.028 & +0.081 & \textbf{-0.169} \\
\bottomrule
\end{tabular}
\end{center}

\begin{center}
\captionof{table}{The PoseBusters checks that any pose fails, pooled over the three pockets. Every other check in the \texttt{dock} profile passes on every pose in both groups and is left out. The prior column uses the warmup poses of one run per pocket (123 poses), the four arms of a pocket having a byte identical warmup; the trained column pools the final window poses of all twelve runs (2700 poses). Pass rates are per check, so they are higher than the PB valid rate of Table~5, which requires every check at once.}
\label{tab:pbchecks}
\begin{tabular}{lrr}
\toprule
PoseBusters check & Prior (\%) & Trained (\%) \\
\midrule
bond lengths & 97.6 & 99.6 \\
bond angles & 97.6 & 99.3 \\
internal steric clash & 99.2 & 99.8 \\
double bond flatness & 79.7 & 85.3 \\
internal energy & 98.3 & 99.1 \\
minimum distance to protein & 99.2 & 99.9 \\
\bottomrule
\end{tabular}
\end{center}

\begin{center}
\captionof{table}{Pairwise cosine similarity between per objective policy gradients, logged every 25 steps and pooled over the three pockets, grouped by the number of objectives active at the logging step. Only the schedules that pass through a given number of active objectives contribute to that row. In a scalarised single trajectory policy gradient, each per objective gradient is a scalar reward times the same $\nabla_\theta \log \pi_\theta$. A high cosine is therefore partly a property of the estimator, and not only a measurement about the objectives.}
\label{tab:cosine}
\begin{tabular}{rrrrrrrl}
\toprule
Active & mean & min & max & \% below & pairs & logging & Schedules \\
objectives & & & & zero & & points & \\
\midrule
2 & 0.67 & 0.37 & 0.85 & 0.0 & 23 & 23 & A3, A4 \\
3 & 0.72 & 0.45 & 0.91 & 0.0 & 18 & 6 & A4 \\
4 & 0.77 & 0.33 & 0.97 & 0.0 & 132 & 22 & A3, A4 \\
5 & 0.77 & 0.40 & 0.96 & 0.0 & 70 & 7 & A4 \\
6 & 0.82 & 0.02 & 0.99 & 0.0 & 2295 & 153 & A1, A2, A3, A4 \\
\bottomrule
\end{tabular}
\end{center}

\begin{center}
\captionof{table}{Properties of the subset of generated molecules whose rings are all seven atoms or fewer, over the last 75 steps of each run. $n$ is the number of docked molecules in the subset, out of 2400 generated for a schedule row. The prior rows take warmup steps 0 to 9 of one run per pocket, 320 molecules, which is the window the property comparison of the main text uses, the four arms sharing an identical warmup. Section~4.9 of the main text pools the four schedule rows of a pocket and sets that pooled figure beside the prior row here. Mean docking scores in this subset are 0.1 to 1.4~kcal/mol weaker than over the full output, because the large ring molecules left out here are also the largest. Schedules are A1 flat, A2 staged weights, A3 staged pairs and A4 adaptive.}
\label{tab:ringfiltered}
\begin{tabular}{llrrrr}
\toprule
Pocket & Schedule & $n$ & $\bar d$ (kcal/mol) & QED & SA \\
\midrule
P0 & prior & 20 & -6.73 & 0.453 & 4.76 \\
 & A1 & 184 & -7.00 & 0.556 & 3.75 \\
 & A2 & 223 & -6.96 & 0.523 & 3.73 \\
 & A3 & 265 & -6.78 & 0.565 & 3.62 \\
 & A4 & 266 & -6.91 & 0.591 & 3.53 \\
\midrule
P1 & prior & 52 & -5.50 & 0.436 & 4.49 \\
 & A1 & 159 & -6.02 & 0.556 & 3.96 \\
 & A2 & 143 & -5.97 & 0.541 & 3.77 \\
 & A3 & 204 & -5.79 & 0.584 & 3.50 \\
 & A4 & 161 & -5.75 & 0.569 & 3.27 \\
\midrule
P2 & prior & 10 & -6.18 & 0.385 & 5.41 \\
 & A1 & 165 & -6.38 & 0.531 & 4.20 \\
 & A2 & 237 & -6.22 & 0.547 & 4.13 \\
 & A3 & 434 & -6.41 & 0.578 & 4.32 \\
 & A4 & 200 & -6.30 & 0.596 & 4.02 \\
\bottomrule
\end{tabular}
\end{center}

\begin{center}
\captionof{figure}{One training step, and where each equation acts. The loop runs to step 524 for A1, A2 and A3, except the A3 run on P2, which a machine interruption ended at step 432. A4 carries an early stopping rule, 100 steps after the last objective enters, which on these runs would have fallen at step 366, 357 and 407. It was not applied: all four arms were run to the same length so that their analysis windows are comparable, which is step 525 on P0 and P1 and step 524 on P2 (Table~\ref{tab:runlengths}). During the shared warmup of steps 0 to 74 no schedule applies and the reward is the validity and size terms alone, so those steps bypass the shaded block. The oracles still run and are logged over the warmup, which is what the prior rows of the tables report, but nothing they return enters the reward. The baseline and the replay buffer are
cleared whenever the reward changes, that is at a stage switch for A2 and A3
and at an objective introduction for A4, so no schedule carries a stale
baseline across a change in what it is being asked to optimise.}
\label{fig:algorithm}
\centering
\includegraphics[width=\textwidth]{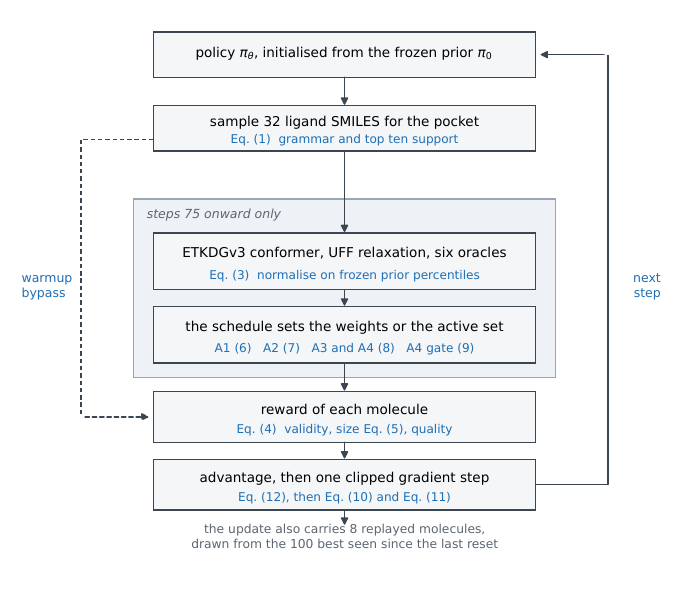}
\end{center}

\begin{center}
\captionof{figure}{Every measured property, prior against trained policy, one panel per
pocket. Each property is scaled onto its own vertical span inside its row, so
the slopes are comparable while the absolute values are the printed numbers.
For the seven directional properties an upward slope is an improvement;
validity and heavy atom count are drawn on their raw direction, and heavy atom count falls because on P2 the prior was generating far above the 18 to 38 atom reward window rather than below it, while on P0 and P1 the prior mean was already inside it. Steric clash and the activity prior are drawn in dashed grey: they are the two properties that move least consistently. Prior uses warmup steps 0 to 9 of one run per pocket, the four arms having an identical warmup, and trained pools the last 30 steps of the four runs.}
\label{fig:beforeafter}
\centering
\includegraphics[width=\textwidth]{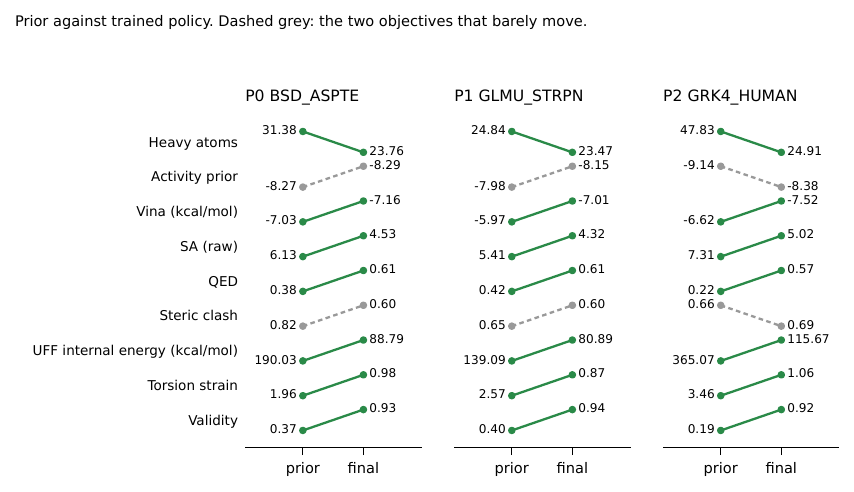}
\end{center}

\begin{center}
\captionof{figure}{Distributions of QED, raw SA, torsion strain and ligand efficiency
over the final window on pocket P0, with schedules ordered A1 at the bottom to
A4 at the top. Whole distributions move, not just the means. Ligand efficiency
is in kcal/mol per heavy atom. Torsion strain is clipped to $[0, 4]$ and ligand
efficiency to $[-0.6, -0.08]$ for display. $n = 1906$, 1983, 1955 and 1964
docked molecules for A1 to A4.}
\label{fig:props}
\centering
\includegraphics[width=\textwidth]{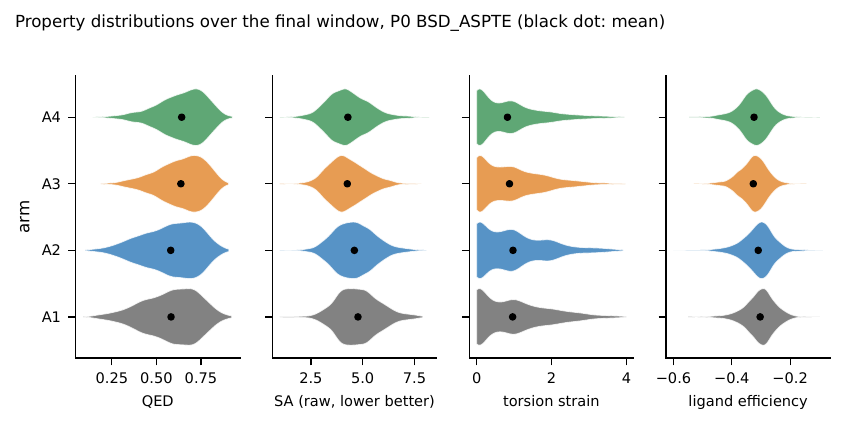}
\end{center}

\begin{center}
\captionof{table}{Published values for context, reproduced from their source papers. They were obtained under different protocols, typically 100 CrossDocked test pockets with 100 molecules each and full redocking, so they are not a controlled comparison and we draw no superiority claim from them. ``nr'' means the source paper reports no value for that quantity. Our own docking is QuickVina 2 at exhaustiveness 4 on an ETKDGv3 conformer over three pockets, which is a different measurement again from either published Vina tier, so it is placed in its own column. SA is the normalised form $(10-\text{SA})/9$ used in the TargetDiff benchmark line. The empty columns are the point in a narrow sense: the quantities this paper optimises are not reported by the source papers of the models it is set beside. Third party measurements of some of them exist, under other definitions, and are compared in Section~4.7.}
\label{tab:context}
\footnotesize
\begin{tabular}{llrrrrrr}
\toprule
Model & Source & Vina & Vina & Ours & QED & SA & Torsion \\
 & & Score & Dock & & & (norm.) & strain \\
\midrule
CrossDocked reference & \cite{qu2024molcraft} & -6.36 & -7.45 & & nr & nr & nr \\
TargetDiff & \cite{qu2024molcraft} & -5.47 & -7.80 & & nr & nr & nr \\
DecompDiff (opt) & \cite{qu2024molcraft} & -5.67 & -8.39 & & nr & nr & nr \\
MolCRAFT & \cite{qu2024molcraft} & -6.59 & -7.92 & & nr & nr & nr \\
3DMolFormer, no RL & \cite{hu20253dmolformer} & -4.20 & -5.03 & & 0.46 & 0.50 & nr \\
3DMolFormer & \cite{hu20253dmolformer} & -6.02 & -9.48 & & 0.49 & 0.78 & nr \\
\midrule
A4 adaptive, P0 & this work & & & -7.08 & 0.642 & 0.64 & 0.83 \\
A4 adaptive, P1 & this work & & & -6.86 & 0.640 & 0.67 & 0.68 \\
A4 adaptive, P2 & this work & & & -7.42 & 0.635 & 0.60 & 0.79 \\
\bottomrule
\end{tabular}
\end{center}

\end{appendices}

\end{document}